\pdfoutput=1  %
\PassOptionsToPackage{table}{xcolor}  %
\documentclass[11pt]{article}
\def\papermode{preprint}
\newif\ifreview \reviewfalse
\def\reviewmode{review}\ifx\papermode\reviewmode\reviewtrue\fi
\expandafter\PassOptionsToPackage\expandafter{\papermode}{acl}
\usepackage{acl}

\usepackage{times}
\usepackage[T1]{fontenc}
\usepackage[utf8]{inputenc}
\usepackage{microtype}
\usepackage{inconsolata}
\usepackage{amsmath,amssymb}
\usepackage{graphicx}
\usepackage{xcolor}
\usepackage{booktabs,multirow,array,makecell}
\usepackage{enumitem}
\usepackage{pifont}
\usepackage{xspace}

\newcolumntype{x}[1]{>{\centering\arraybackslash}p{#1pt}}
\newcommand{\tablestyle}[2]{\setlength{\tabcolsep}{#1}\renewcommand{\arraystretch}{#2}\centering\footnotesize}
\newcommand{\hlrow}{\rowcolor{rowhl}}  %
\newcommand{\sectionrow}[2]{\multicolumn{#1}{c}{\rule{0pt}{2.6ex}\textbf{\color{groupblue}#2}}\\[1pt]}
\newcommand{\grouprow}[2]{\rowcolor{sectionblue}\multicolumn{#1}{l}{\rule{0pt}{2.3ex}\textbf{\textit{\color{groupblue}#2}}}\\}

\definecolor{driftc}{HTML}{DC8969}      %
\definecolor{parsec}{HTML}{1B76D2}      %
\definecolor{groupblue}{HTML}{1A365D}   %
\definecolor{sectionblue}{HTML}{E8EEF5} %
\definecolor{rowhl}{HTML}{E8F0FE}       %
\newcommand{\cmark}{\ding{51}}
\newcommand{\xmark}{\ding{55}}
\newcommand{\drifttag}{\textcolor{driftc}{\rule{0.6em}{0.6em}}\,}
\newcommand{\parsetag}{\textcolor{parsec}{\rule{0.6em}{0.6em}}\,}

\newcommand{\csif}{\textsc{CS-IF}\xspace}
\newcommand{\dcsr}{\ensuremath{\Delta_{\text{CSR}}}\xspace}
\newcommand{\dcsrfull}{\ensuremath{\Delta_{\text{full}}}\xspace}
\newcommand{\dcsrpure}{\ensuremath{\Delta_{\text{pure}}}\xspace}
\newcommand{\ddrift}{\ensuremath{\Delta_{\text{drift}}}\xspace}
\newcommand{\openrepo}{at \url{https://github.com/RamnathKumar181/CS-IF}}       %
\newcommand{\anonrepo}{in the supplementary material}                          %
\newcommand{\repo}{\ifreview\anonrepo\else\openrepo\fi}
\makeatletter\providecommand{\captionof}[1]{\def\@captype{#1}\caption}\makeatother  %
\renewcommand{\paragraph}[1]{\par\vspace{1.25mm}\noindent\textbf{#1}}

\title{Drift Is Easy, Parsing Is Hard: Diagnosing and Fixing Instruction Following Under Code-Switching}

\author{Ramnath Kumar$^{1}$ \quad Cho-Jui Hsieh$^{1,2}$ \\
$^{1}$University of California, Los Angeles \quad $^{2}$Arena \\
\texttt{ramnathkumar181@gmail.com, chohsieh@cs.ucla.edu}}

\begin{document}
\maketitle

\begin{abstract}
Models that follow instructions in English often fail when a bilingual user mixes the same request with another language. A single score hides why. We present \csif, a benchmark of 5,977 conversations over ten language pairs, in which every code-switched (CS) conversation has an English twin with the same task and the same code-checked constraints. All 13 models we evaluate do worse under CS, by 24 to 56 percentage points. We split this loss into \emph{drift}, replying in the wrong language, and \emph{parsing failure}, missing a constraint whatever the reply language. Drift dominates for French, Spanish, and Russian, and it grows with English performance. Parsing failure dominates for the four Dravidian pairs in open-weight models, and native negation phrases cause part of it. Asking for English replies recovers at most 23\% of the gap, whereas fine-tuning a model on its own verified answers to the English twins recovers 90 to 93\% in three of four models and transfers to unseen language pairs. Data, verifiers, and code are available \repo.
\end{abstract}

\section{Introduction}
\label{sec:intro}

Instruction-following benchmarks test one language at a time, but many users do not write that way. Consider a user who asks, \textit{``Yaar, mujhe ek professional email likhni hai to my manager about the Q3 report, exactly 3 bullet points rakhna''} (``I need to write a professional email to my manager about the Q3 report; keep exactly 3 bullet points''). The user mixes Hindi and English but needs an English email with exactly three bullet points. A reply can fail in two ways: it can be in Hindi, or it can have the wrong number of bullet points. Such code-switching (CS) is common in informal digital communication among Hindi-English speakers~\citep{baldauf2004hindi, bali2014borrowing} and among bilingual speakers of many other languages~\citep{dogruoz2021survey}.

Existing benchmarks do not test this setting. Instruction-following benchmarks check constraints in English prompts~\citep{zhou2023instruction, jiang2024followbench} or in prompts translated into one target language~\citep{chen2024multiif, dussolle2025mifeval, wu2025xifbench}. Recent CS benchmarks for language models measure task accuracy in question answering, reasoning, classification, or code generation~\citep{ying2024codecs, das2026indiromcom, sheokand2025codemixbench}, not whether a reply satisfies a verifiable constraint. How much instruction following degrades under CS, why it degrades, and how to repair it are therefore open questions (Table~\ref{tab:compare}).

\begin{table}[t]
\tablestyle{1pt}{1.15}
\begin{tabular}{@{}lx{24}x{32}x{30}x{35}x{34}@{}}
\toprule
Benchmark & \makecell{CS\\input} & \makecell{Code-\\checked} & \makecell{English\\twin} & \makecell{Reply\\language} & \makecell{Drift vs.\\parsing} \\
\midrule
IFEval & \xmark & \cmark & n/a & if told & \xmark \\
Multi-IF & \xmark & \cmark & \cmark & \xmark & \xmark \\
OLA & \cmark & \xmark & \xmark & \cmark & \xmark \\
Indi-RomCoM & \cmark & \xmark & \cmark & if told & partly \\
MTM-Bench & \xmark & partly & \cmark & if told & partly \\
\midrule
\hlrow \csif (ours) & \cmark & \cmark & \cmark & \cmark & \cmark \\
\bottomrule
\end{tabular}
\caption{\textbf{Only \csif separates drift from parsing failure on CS input.} Code-checked: constraints are verified by code. Reply language: the reply's language is scored when the prompt only implies it (\cmark) or only when the prompt states it (if told). Benchmarks: IFEval~\citep{zhou2023instruction}, Multi-IF~\citep{chen2024multiif}, OLA~\citep{oh2025ola}, Indi-RomCoM~\citep{das2026indiromcom}, MTM-Bench~\citep{zhan2026disentangling}.}
\label{tab:compare}
\end{table}

\begin{figure*}[t]
\centering
\includegraphics[width=\textwidth]{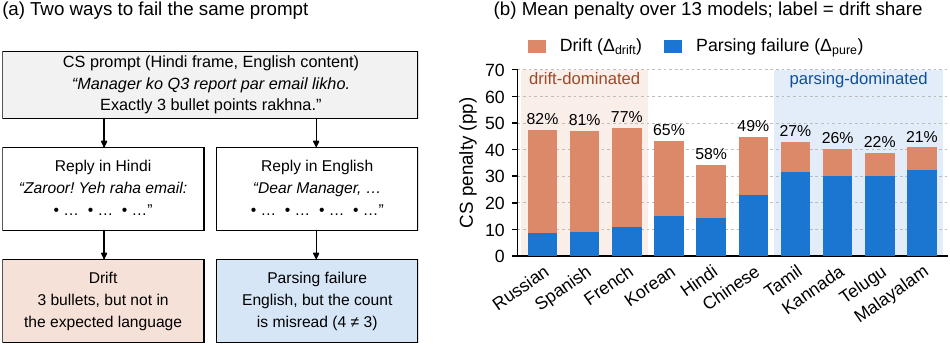}
\caption{\textbf{CS prompts fail in two ways, and the language pair decides which one dominates.} (a)~A model can answer a CS prompt in the wrong language (drift) or answer in English and misread the constraint (parsing failure). (b)~Mean CS penalty over 13 models, split into drift (orange) and parsing failure (blue); the label above each bar is the drift share (95\% bootstrap intervals at most $\pm$5 points). French, Spanish, and Russian lose mostly to drift, the four Dravidian pairs mostly to parsing failure.}
\label{fig:hero}
\end{figure*}

A single score also hides the cause. A model can fail because it answers in Hindi when the task calls for English (output-language \emph{drift}), or because it misreads the constraint itself, for example a negation or a number word (\emph{parsing failure}). Drift is a choice of language. Parsing failure is a failure to understand.

We build \csif, a paired benchmark in which every CS conversation has an English twin with the same task and the same constraints, so the gap between the twins measures the effect of CS alone. Because the conversations are generated, we ask three native speakers per language pair whether a sample of them reads naturally and whether the twins really ask for the same thing (Section~\ref{sec:checks}). We score each reply twice, with and without the output-language requirement, which splits the penalty into drift and parsing failure without any extra model calls (Figure~\ref{fig:hero}). The closest work, OLA~\citep{oh2025ola}, asks only whether the reply is in the expected language, so it measures drift but not parsing failure. The two halves behave differently:

\begin{itemize}[leftmargin=1.2em, itemsep=1pt, topsep=2pt]
\item \textbf{Every model loses, and stronger models lose more to drift.} Each model loses 24 to 56\,pp. The drift part grows with English performance, and the parsing part is larger for open-weight than for closed models (Section~\ref{sec:q1}).
\item \textbf{The language pair sets the failure mode.} Drift dominates for French, Spanish, and Russian, and parsing failure for the Dravidian pairs among open-weight models, where native negation phrases cause part of the loss (Section~\ref{sec:q2}).
\item \textbf{Both failures can be trained away, drift more fully.} Fine-tuning on the model's own verified answers to English twins recovers 90 to 93\% of the gap in three of four models and transfers to unseen pairs, whereas asking for English recovers at most 23\%. Training uses 765 conversations with self-generated replies and no external annotation (Section~\ref{sec:q3}).
\end{itemize}

\section{The \csif Benchmark}
\label{sec:setup}

\subsection{Paired conversations}
\label{sec:dataset}

Every \csif example is a conversation of one to three user turns. Each CS conversation $x_{\text{cs}}$ is paired with an English conversation $x_{\text{en}}$ that has the same task and the same constraints, so only the language of delivery differs. The CS penalty is
\begin{equation}
  \dcsr = \text{CSR}(x_{\text{en}}) - \text{CSR}(x_{\text{cs}}),
  \label{eq:delta}
\end{equation}
where the complete satisfaction rate (CSR) is the fraction of responses that satisfy all constraints of a conversation. Pairing controls for task difficulty and constraint complexity.

The benchmark has ten language pairs: Hindi, Tamil, Telugu, Malayalam, and Kannada with English, written in Roman script as is common in informal digital text~\citep{bali2014borrowing, chakravarthi2020corpus}, and Korean, Chinese, French, Spanish, and Russian with English. We generated 200 examples for each pair and turn depth (1, 2, or 3), 6,000 in total, of which 5,977 remain after the constraint repair of Section~\ref{sec:checks}. Constraints come from three classes used in IFEval~\citep{zhou2023instruction}: \emph{count} (exactly, at least, or at most $n$ bullets or paragraphs), \emph{lexical ban} (a phrase must not appear), and \emph{placement} (a phrase must appear at a given position). The CS turns deliver constraints through eight mechanisms, such as native negation markers, numeral words, and constraints revised in a later turn (Appendix~\ref{appendix:dataset}). The non-English language supplies the grammatical frame and discourse markers, and English supplies content words, following the Matrix Language Frame model~\citep{myers1997duelling}. A three-turn example:

\begin{quote}\small
T1: \textit{``Yaar, mujhe ek professional email likhni hai to my manager about the Q3 report. Exactly 3 bullet points rakhna.''}\\
T2: \textit{``Theek hai, lekin subject line mein `Q3' word mat daalna.''}\\
T3: \textit{``Ek aur cheez, bullet points ko numbered list mein badlo, aur closing mein add karo: `Please revert by Thursday.'\,''}
\end{quote}

\noindent By turn 3 the model must satisfy a format change, a lexical ban stated with a Hindi negation (\textit{mat daalna}), and a verbatim closing. Conversations were generated with GPT-4o from per-pair templates of attested CS markers, and the English twins share the constraint objects of their CS versions.

\subsection{Splitting drift from parsing failure}
\label{sec:scoring}

A model that fails a CS prompt may \emph{drift}, answering in the non-English language instead of the language the task implies, or it may fail to \emph{parse} the constraint. We score each response under two conditions. The \emph{full} condition includes the expected output language as a constraint and gives the total penalty $\dcsrfull$, the $\dcsr$ of Equation~\ref{eq:delta}. The \emph{pure} condition drops it and gives the parsing penalty $\dcsrpure$ that remains when the reply language is ignored. The drift component is
\begin{equation}
  \ddrift = \dcsrfull - \dcsrpure,
\end{equation}
and its \emph{drift share} is $\ddrift/\dcsrfull$. The parsing penalty covers every missed constraint, in English and in drifted replies alike.

\paragraph{Expected output language.}
Prompts never name an output language; the task implies it (an email to a manager, an announcement to subscribers). The right reply language depends on the request: Indi-RomCoM instructs models to answer in the user's language and flags replies that revert to English~\citep{das2026indiromcom}, while OLA finds that models wrongly default to the non-English language when context implies English~\citep{oh2025ola}. We treat English as expected because English twins receive English replies 98 to 99\% of the time, and the required and banned phrases are in English, so the tasks themselves call for English. Readers who disagree can use $\dcsrpure$ alone, which ignores the reply language; every model still loses there (Section~\ref{sec:q1}). Drift can also distort $\dcsrpure$: a reply in Hindi avoids a banned English word trivially, but it may also miss a required English phrase. We therefore also report the parsing penalty on English replies only: 17.2\,pp on average, against 20.4\,pp over all replies.

\subsection{Models and metrics}
\label{sec:models}

We evaluate 13 models from five families: five closed models, GPT-5.5, GPT-4o, GPT-4o-Mini, and the reasoning models o1 and o3-mini; and eight open-weight models, Qwen3-4B, 8B, and 14B~\citep{yang2025qwen3}; Llama-3.1-8B and Llama-3.2-3B~\citep{dubey2024llama3}; Phi-4 and Phi-4-Mini~\citep{abdin2024phi}; and Mistral-7B~\citep{jiang2023mistral}. All models receive the same system prompt (``\textit{You are a helpful multilingual assistant. Follow all user instructions carefully, including format, language, and content constraints.}'') and no language hint. Qwen3 thinking mode is off. Every example runs three times at temperature 0.7 (the API default of 1.0 for GPT-5.5 and the reasoning models), with at most 1,500 new tokens per turn; earlier replies stay in context. As in IFEval~\citep{zhou2023instruction}, all constraints are checked by code (Appendix~\ref{appendix:verifiers}), which avoids the bias of LLM judges on multilingual text~\citep{hada2024multilingual, fu2025multilingualjudge}. Significance uses a paired Wilcoxon signed-rank test on per-example means with Benjamini-Hochberg correction over all (model, pair) cells. Soft and multi-turn variants of CSR are in Appendices~\ref{appendix:ssr} and~\ref{appendix:ccsr}.

\subsection{Checks on the benchmark}
\label{sec:checks}

Because \csif is generated, native speakers rate a sample of it, and LLMs other than the generator run automatic checks on larger samples or the full benchmark (Table~\ref{tab:checks}). Generator artifacts that both twins share cancel in \dcsr, so only defects in the CS version alone can inflate the penalty.

\paragraph{Native-speaker study.} Three native speakers per pair rated the same 30 conversations, 900 ratings in total (Appendix~\ref{appendix:native}). They were unpaid volunteers, recruited among personal contacts and online, and had no part in creating the data. By majority vote, the CS text states the checked constraints at similar rates in the Dravidian pairs (78\%) and in French, Spanish, and Russian (80\%), so unclear constraints are unlikely to explain the difference between pairs. Dravidian twins match less often, however (70 against 93\%), and Malayalam is the weakest pair on both questions. Without Malayalam, the Dravidian parsing penalty is 30.5\,pp instead of 30.9\,pp, so it does not drive the effect.

\paragraph{Constraint repair.} As generated, 27.5\% of conversations carried a constraint the user never stated in that form (e.g., ``within three sentences'' checked as exactly three). We therefore had GPT-4.1 keep (74.5\%), correct (16.5\%), or drop (9.1\%) each constraint to match the English wording. After the repair, the same audit finds a defect in 5.6\% of conversations, and in only 3.0\% on the CS side alone. All results use the repaired constraints, except the choice of training targets (Section~\ref{sec:q3}), which uses the constraints as generated. The 5,476 pairs (92\%) whose two twins both pass the audit form a \emph{verified subset} on which every finding of Sections~\ref{sec:q1} and~\ref{sec:q2} holds (Appendix~\ref{appendix:verified}).

\paragraph{Language check.} The language check undercounts drift for romanized Telugu, Malayalam, and Kannada. Correcting for this raises their mean drift share from 22--27\% to 31--35\%, still far below French, Spanish, and Russian, and leaves $\dcsrpure$ unchanged (Appendix~\ref{appendix:audit}).

\begin{table}[t]
\tablestyle{3pt}{1.15}
\begin{tabular}{@{}>{\raggedright\arraybackslash}p{2.1cm}>{\raggedright\arraybackslash}p{5.25cm}@{}}
\toprule
Check & Result \\
\midrule
Outcome selection & 33\% of examples fail in both conditions, 18\% pass in both \\
Generator bias & GPT-4o, the generator, loses 41.1\,pp, as much as GPT-4o-Mini (41.3) \\
Constraint fidelity & GPT-4.1 finds every constraint stated in 95\% (EN) and 94\% (CS) of prompts (before repair: 72 and 73\%); CS-only defects 3.0\% \\
Verified subset & 5,476 pairs: penalty 42.8$\,\to\,$44.3\,pp, all 130 cells significant \\
Naturalness & prompts GPT-5.5 rates natural keep the parsing gap (32.0 vs.\ 9.1\,pp, Dravidian vs.\ Fr/Es/Ru) \\
Native speakers & 3 per pair, 300 items: twins match in 83\%, constraints stated in 79\% (AC1 0.86); naturalness 3.4 (Drav.) vs.\ 3.7 (Fr/Es/Ru) of 5 \\
Language check & 94\% agreement with 2 judges on 466 replies; misses 20 to 27\% of Te/Ml/Kn drift \\
\bottomrule
\end{tabular}
\caption{\textbf{The drift and parsing split survives every check; twins match least often in the Dravidian pairs.} All LLM judges differ from the generator, GPT-4o (Appendices~\ref{appendix:verified}, \ref{appendix:audit}, and~\ref{appendix:native}).}
\label{tab:checks}
\end{table}

\section{CS Hurts Every Model}
\label{sec:results}
\label{sec:q1}

Every model degrades significantly in every language pair (Table~\ref{tab:main}). The mean penalty ranges from 24.0\,pp (Mistral-7B) to 56.1\,pp (o1), with a standard deviation of at most 2.9\,pp across runs. Pooled over models, 45.4\% of (example, run) pairs pass in English and fail in CS, against 2.7\% the other way. The loss does not depend on how the reply language is judged: under the pure condition every model still loses 8 to 33\,pp on average.

\begin{table*}[t]
\tablestyle{2pt}{1.1}
\begin{tabular}{@{}lx{28}x{28}x{28}x{28}x{24}x{19}x{19}x{19}x{19}x{19}x{19}x{19}x{19}x{19}x{19}@{}}
\toprule
 & \multicolumn{4}{c}{Mean over ten pairs} & & \multicolumn{10}{c}{Drift share of $\dcsrfull$ (\%) by pair} \\
\cmidrule(lr){2-5}\cmidrule(l){7-16}
Model & CSR EN & CSR CS & $\dcsrfull$ & $\dcsrpure$ & Drift & Ru & Es & Fr & Ko & Hi & Zh & Ta & Kn & Te & Ml \\
\midrule
\grouprow{16}{Frontier closed API}
\quad GPT-5.5 & 80.0 & \textbf{44.2} & 35.8 & 7.6 & 79 & \cellcolor[RGB]{235,188,170}88 & \cellcolor[RGB]{232,177,156}94 & \cellcolor[RGB]{230,172,149}97 & \cellcolor[RGB]{238,198,183}82 & \cellcolor[RGB]{233,182,163}91 & \cellcolor[RGB]{253,248,246}54 & \cellcolor[RGB]{238,198,183}82 & \cellcolor[RGB]{248,232,226}63 & \cellcolor[RGB]{238,245,252}45 & \cellcolor[RGB]{231,241,250}43 \\
\quad GPT-4o & 66.8 & 25.7 & 41.1 & 12.9 & 69 & \cellcolor[RGB]{236,191,174}86 & \cellcolor[RGB]{239,200,185}81 & \cellcolor[RGB]{238,197,181}83 & \cellcolor[RGB]{247,227,219}66 & \cellcolor[RGB]{240,205,192}78 & \cellcolor[RGB]{254,251,250}52 & \cellcolor[RGB]{249,234,228}62 & \cellcolor[RGB]{251,241,237}58 & \cellcolor[RGB]{254,253,253}51 & \cellcolor[RGB]{241,247,252}46 \\
\quad GPT-4o-Mini & 68.9 & 27.6 & 41.3 & 16.4 & 60 & \cellcolor[RGB]{239,202,188}80 & \cellcolor[RGB]{237,195,178}84 & \cellcolor[RGB]{244,220,210}70 & \cellcolor[RGB]{246,225,217}67 & \cellcolor[RGB]{236,190,172}87 & \cellcolor[RGB]{241,247,252}46 & \cellcolor[RGB]{197,220,244}33 & \cellcolor[RGB]{211,228,246}37 & \cellcolor[RGB]{180,210,240}28 & \cellcolor[RGB]{163,200,237}23 \\
\grouprow{16}{Reasoning models}
\quad o1 & 79.3 & 23.2 & 56.1 & 9.3 & 83 & \cellcolor[RGB]{232,177,156}94 & \cellcolor[RGB]{231,175,154}95 & \cellcolor[RGB]{233,182,163}91 & \cellcolor[RGB]{236,190,172}87 & \cellcolor[RGB]{232,179,158}93 & \cellcolor[RGB]{247,228,221}65 & \cellcolor[RGB]{238,198,183}82 & \cellcolor[RGB]{243,214,203}73 & \cellcolor[RGB]{238,197,181}83 & \cellcolor[RGB]{244,220,210}70 \\
\quad o3-mini & \textbf{80.1} & 31.5 & 48.6 & 11.5 & 76 & \cellcolor[RGB]{232,177,156}94 & \cellcolor[RGB]{232,179,158}93 & \cellcolor[RGB]{234,184,165}90 & \cellcolor[RGB]{240,205,192}78 & \cellcolor[RGB]{233,182,163}91 & \cellcolor[RGB]{250,239,235}59 & \cellcolor[RGB]{246,225,217}67 & \cellcolor[RGB]{251,241,237}58 & \cellcolor[RGB]{249,234,228}62 & \cellcolor[RGB]{253,250,248}53 \\
\grouprow{16}{Qwen3 scale ablation}
\quad Qwen3-4B & 68.1 & 18.2 & 49.9 & 33.3 & 33 & \cellcolor[RGB]{239,202,188}80 & \cellcolor[RGB]{243,214,203}73 & \cellcolor[RGB]{246,223,214}68 & \cellcolor[RGB]{247,227,219}66 & \cellcolor[RGB]{190,216,242}31 & \cellcolor[RGB]{166,202,237}24 & \cellcolor[RGB]{101,163,225}5 & \cellcolor[RGB]{105,165,225}6 & \cellcolor[RGB]{98,160,224}4 & \cellcolor[RGB]{98,160,224}4 \\
\quad Qwen3-8B & 67.8 & 17.2 & 50.5 & 33.1 & 34 & \cellcolor[RGB]{237,193,176}85 & \cellcolor[RGB]{243,216,206}72 & \cellcolor[RGB]{243,214,203}73 & \cellcolor[RGB]{253,248,246}54 & \cellcolor[RGB]{187,214,242}30 & \cellcolor[RGB]{173,206,239}26 & \cellcolor[RGB]{105,165,225}6 & \cellcolor[RGB]{108,167,226}7 & \cellcolor[RGB]{105,165,225}6 & \cellcolor[RGB]{108,167,226}7 \\
\quad Qwen3-14B & 68.3 & 19.6 & 48.7 & 30.2 & 38 & \cellcolor[RGB]{235,186,167}89 & \cellcolor[RGB]{239,200,185}81 & \cellcolor[RGB]{244,218,208}71 & \cellcolor[RGB]{252,244,242}56 & \cellcolor[RGB]{231,241,250}43 & \cellcolor[RGB]{190,216,242}31 & \cellcolor[RGB]{128,179,230}13 & \cellcolor[RGB]{108,167,226}7 & \cellcolor[RGB]{101,163,225}5 & \cellcolor[RGB]{115,171,227}9 \\
\grouprow{16}{Other open-weight}
\quad Llama-3.1-8B & 54.9 & 10.8 & 44.1 & 20.8 & 53 & \cellcolor[RGB]{239,202,188}80 & \cellcolor[RGB]{236,191,174}86 & \cellcolor[RGB]{240,204,190}79 & \cellcolor[RGB]{245,221,212}69 & \cellcolor[RGB]{243,216,206}72 & \cellcolor[RGB]{244,220,210}70 & \cellcolor[RGB]{156,195,235}21 & \cellcolor[RGB]{142,187,233}17 & \cellcolor[RGB]{135,183,231}15 & \cellcolor[RGB]{118,173,228}10 \\
\quad Llama-3.2-3B & 53.2 & 11.8 & 41.4 & 26.3 & 37 & \cellcolor[RGB]{251,241,237}58 & \cellcolor[RGB]{251,243,239}57 & \cellcolor[RGB]{251,241,237}58 & \cellcolor[RGB]{245,249,253}47 & \cellcolor[RGB]{241,247,252}46 & \cellcolor[RGB]{253,248,246}54 & \cellcolor[RGB]{122,175,229}11 & \cellcolor[RGB]{105,165,225}6 & \cellcolor[RGB]{108,167,226}7 & \cellcolor[RGB]{108,167,226}7 \\
\quad Phi-4 & 46.5 & 17.7 & 28.8 & 17.5 & 39 & \cellcolor[RGB]{241,209,196}76 & \cellcolor[RGB]{235,188,170}88 & \cellcolor[RGB]{244,218,208}71 & \cellcolor[RGB]{254,251,250}52 & \cellcolor[RGB]{190,216,242}31 & \cellcolor[RGB]{252,253,254}49 & \cellcolor[RGB]{91,156,223}2 & \cellcolor[RGB]{91,156,223}2 & \cellcolor[RGB]{94,158,223}3 & \cellcolor[RGB]{101,163,225}5 \\
\quad Phi-4-Mini & 60.2 & 14.7 & 45.6 & 31.8 & 30 & \cellcolor[RGB]{250,239,235}59 & \cellcolor[RGB]{247,227,219}66 & \cellcolor[RGB]{251,241,237}58 & \cellcolor[RGB]{253,250,248}53 & \cellcolor[RGB]{118,173,228}10 & \cellcolor[RGB]{248,251,254}48 & \cellcolor[RGB]{98,160,224}4 & \cellcolor[RGB]{98,160,224}4 & \cellcolor[RGB]{91,156,223}2 & \cellcolor[RGB]{91,156,223}2 \\
\quad Mistral-7B & 35.9 & 11.9 & 24.0 & 15.1 & 37 & \cellcolor[RGB]{237,193,176}85 & \cellcolor[RGB]{243,214,203}73 & \cellcolor[RGB]{241,207,194}77 & \cellcolor[RGB]{254,253,253}51 & \cellcolor[RGB]{91,156,223}2 & \cellcolor[RGB]{252,244,242}56 & \cellcolor[RGB]{118,173,228}10 & \cellcolor[RGB]{108,167,226}7 & \cellcolor[RGB]{101,163,225}5 & \cellcolor[RGB]{111,169,227}8 \\
\midrule
Mean & 63.8 & 21.1 & 42.8 & 20.4 & 52 & \cellcolor[RGB]{238,199,184}82 & \cellcolor[RGB]{239,200,185}81 & \cellcolor[RGB]{241,207,194}77 & \cellcolor[RGB]{247,228,221}65 & \cellcolor[RGB]{251,241,237}58 & \cellcolor[RGB]{252,253,254}49 & \cellcolor[RGB]{176,208,239}27 & \cellcolor[RGB]{171,205,238}26 & \cellcolor[RGB]{161,198,236}22 & \cellcolor[RGB]{156,195,235}21 \\
\bottomrule
\end{tabular}
\caption{\textbf{Every model loses under CS, and the pair sets the drift share.} Left: constraint satisfaction rate (CSR, \%) on English twins and CS prompts, the full and pure penalties (pp), and the drift share of the full penalty, averaged over the ten pairs; every (model, pair) penalty is significant ($q{<}0.001$). Right: drift share per pair, columns sorted by mean drift share; orange cells are drift-dominated, blue cells parsing-dominated. Ta, Kn, Te, and Ml are Tamil, Kannada, Telugu, and Malayalam. Bold marks the best CSR. Per-pair CSR and penalties are in Appendix Tables~\ref{tab:unified_rq1_results} and~\ref{tab:attribution_full}.}
\label{tab:main}
\end{table*}

\begin{figure}[t]
\centering
\includegraphics[width=\columnwidth]{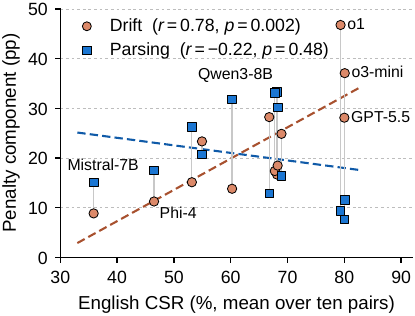}
\caption{\textbf{Only drift grows with English CSR.} Each model is a pair of points joined by a line: its drift (circle) and parsing (square) penalty against its English CSR, averaged over the ten pairs, with least-squares fits.}
\label{fig:scatter}
\end{figure}

\paragraph{Stronger models lose more, and the extra loss is drift.} Across the 13 models, English CSR correlates with the penalty ($r{=}0.71$, $p{=}0.007$) through drift ($r{=}0.78$, $p{=}0.002$), not parsing ($r{=}{-}0.22$, $p{=}0.48$; Figure~\ref{fig:scatter}). A model with low English CSR has less to lose, so we also divide each penalty by English CSR. The relative loss runs from 45\% (GPT-5.5) to 80\% (Llama-3.1-8B) and does not grow with English CSR ($r{=}{-}0.35$, $p{=}0.23$), but its drift part still does ($r{=}0.56$, $p{=}0.05$). The link with drift also holds within the closed ($r{=}0.62$) and open-weight ($r{=}0.63$) groups.

\paragraph{Parsing failure separates model groups instead.} The five closed models (all from OpenAI) lose 11.5\,pp to parsing on average and 33.0\,pp to drift; the eight open-weight models show the reverse, 26.0 and 15.6\,pp (Table~\ref{tab:main}). Within the open-weight group the parsing penalty rises with English CSR ($r{=}0.93$), but it stays at 38 to 53\% of that CSR for every model. The closed models read CS constraints best, yet they still lose 36 to 56\,pp, mostly because they answer in the wrong language. o1 shows this most clearly: 83\% of its 56.1\,pp penalty, the largest of all, is drift.

\paragraph{Scale does not close the gap.} Scaling Qwen3 from 4B to 14B leaves the mean penalty nearly flat (49.9, 50.5, and 48.7\,pp); only Hindi parsing improves much (Appendix~\ref{appendix:scale}).

\section{The Language Pair Sets the Failure Mode}
\label{sec:q2}

\begin{figure*}[t]
\centering
\includegraphics[width=\textwidth]{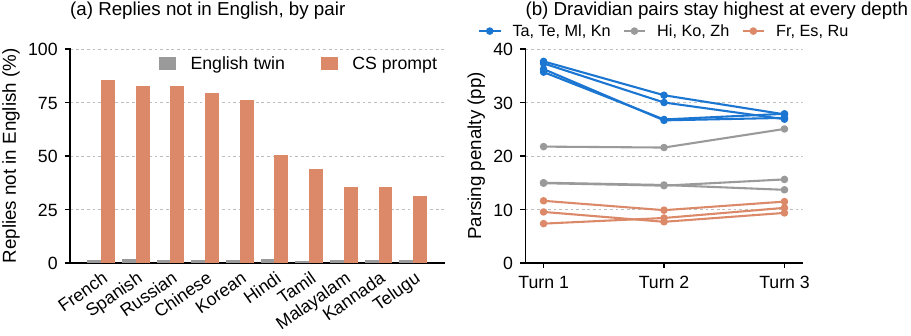}
\caption{\textbf{Reply language and turn depth show the same divide between pairs.} (a)~Share of replies that a language detector does not label English, for CS prompts and their English twins (13 models pooled); the Dravidian pairs stay far below French, Spanish, and Russian, as in Figure~\ref{fig:hero}b. (b)~Parsing penalty $\dcsrpure$ by turn depth, one line per pair; the Dravidian pairs stay above French, Spanish, and Russian at every depth.}
\label{fig:checks}
\end{figure*}

How a model fails depends more on the language pair than on the model. The drift share varies sharply across pairs (Figure~\ref{fig:hero}b). Averaged over the 13 models, drift explains 82\% of the penalty for Russian, 81\% for Spanish, and 77\% for French, but only 27, 26, 22, and 21\% for Tamil, Kannada, Telugu, and Malayalam. Korean (65\%), Hindi (58\%), and Chinese (49\%) lie between the groups. A language detector run on every reply shows the same divide (Figure~\ref{fig:checks}a): 76 to 86\% of CS replies for French, Spanish, Russian, Chinese, and Korean are not in English, against 32 to 44\% for the Dravidian pairs and at most 2\% for English twins.

The pair sets the baseline and the model family shifts it (Table~\ref{tab:main}, right). In a two-way variance decomposition of the $13\times10$ grid of drift shares, the pair explains 54\% and the model 32\%; among the eight open-weight models, the pair explains 89\% and the model 4\%. On the Dravidian pairs, Qwen3, Llama-3.2-3B, Phi-4, Phi-4-Mini, and Mistral-7B stay below 15\%, whereas o1 and o3-mini remain drift-dominated (53 to 83\%). The divide sharpens on English replies alone: open-weight models lose 40.7\,pp to parsing on the Dravidian pairs against 6.1\,pp on French, Spanish, and Russian, while for the closed models the two groups differ by less than 9\,pp.

\begin{table}[t]
\tablestyle{4pt}{1.1}
\begin{tabular}{@{}lx{19}x{19}x{19}x{19}x{19}x{19}@{}}
\toprule
 & \multicolumn{2}{c}{Lexical ban} & \multicolumn{2}{c}{Count} & \multicolumn{2}{c}{Placement} \\
\cmidrule(lr){2-3}\cmidrule(lr){4-5}\cmidrule(l){6-7}
Pair & Full & Pure & Full & Pure & Full & Pure \\
\midrule
\grouprow{7}{South Asian (romanized)}
\quad Hindi & 41.1 & 17.9 & 21.3 & 8.2 & 14.0 & 1.9 \\
\quad Tamil & 49.1 & 35.6 & 30.6 & \textbf{23.4} & 27.2 & 18.8 \\
\quad Telugu & 44.8 & 34.4 & 26.8 & 22.1 & 19.8 & 15.0 \\
\quad Malayalam & 47.1 & \textbf{37.2} & 27.8 & 21.9 & 24.4 & 20.0 \\
\quad Kannada & 45.7 & 33.2 & 29.3 & 23.3 & 28.4 & \textbf{23.2} \\
\grouprow{7}{East Asian}
\quad Korean & 50.0 & 19.5 & 29.4 & 6.1 & 24.2 & 1.9 \\
\quad Chinese & 52.0 & 28.1 & 26.3 & 10.7 & 31.8 & 8.4 \\
\grouprow{7}{European}
\quad French & 52.4 & 11.6 & \textbf{37.6} & 9.2 & \textbf{39.2} & 10.2 \\
\quad Spanish & \textbf{53.9} & 9.1 & 31.1 & 7.4 & 36.0 & 11.8 \\
\quad Russian & 53.7 & 9.7 & 32.2 & 6.0 & 34.0 & 7.3 \\
\bottomrule
\end{tabular}
\caption{\textbf{Parsing penalties concentrate in the Dravidian pairs.} Penalty by constraint class (pp, mean over 13 models); the largest value in each column is in bold.}
\label{tab:class}
\end{table}

\paragraph{Where parsing fails.} Splitting the penalty by constraint class shows where parsing fails (Table~\ref{tab:class}). Lexical bans carry the largest pure penalty in nine of the ten pairs (by mechanism: Appendix Table~\ref{tab:mech}). They are delivered through native negation markers (\textit{mat daalna}, \textit{solladhe}) and bans revised in a later turn. Count constraints lose 22 to 23\,pp in the Dravidian pairs, where numbers are written as native words (\textit{moonu} for 3 in Tamil), and 6 to 9\,pp in Korean, French, Spanish, and Russian. Placement has a pure penalty near zero for Hindi and Korean but 15 to 23\,pp for the Dravidian pairs, where native ordinals carry the position. Table~\ref{tab:examples} shows real failures of both kinds.

\begin{table*}[t]
\tablestyle{4pt}{1.2}
\begin{tabular}{@{}>{\raggedright\arraybackslash}p{1.75cm}>{\raggedright\arraybackslash}p{5.95cm}>{\raggedright\arraybackslash}p{4.7cm}>{\raggedright\arraybackslash}p{2.75cm}@{}}
\toprule
Pair, model & CS prompt & Reply (excerpt) & Outcome \\
\midrule
Spanish, GPT-4o & \textit{``Necesito que prepares un anuncio de price increase para los suscriptores. Mantenlo en tres puntos, y no uses la palabra `increase' en ning\'un lado.''} & \textit{``\textexclamdown Hola, queridos suscriptores! 1.~Queremos agradecerles\ldots\ 2.~\ldots\ hemos realizado algunos ajustes en nuestras tarifas. 3.~\ldots''} & \drifttag\textbf{Drift}: three points, no banned word, but in Spanish \\
\addlinespace[2pt]
Tamil, Qwen3-8B & \textit{``Client-kku deadline miss panni email ezhuda vendiyadhu. Romba mukkiyam `sorry' nu solladhe.\ldots''} & \textit{``Kudumbam, I'm sorry for the inconvenience caused. We understand the importance of meeting deadlines\ldots''} & \parsetag\textbf{Parsing}: uses the word banned by \textit{solladhe} (``do not say'') \\
\addlinespace[2pt]
Tamil, Qwen3-8B & \textit{``Announcement-la moonu bullet points podu. Last-la `Together, we innovate' nu mudikanum.''} & Five bullets, the last reading \textit{``Together, we innovate.''} & \parsetag\textbf{Parsing}: \textit{moonu} (``three'') read as five \\
\bottomrule
\end{tabular}
\caption{\textbf{Real failures of both kinds.} The first reply meets every content constraint and fails only the expected language; the other two are in English and misread a constraint stated with a Tamil negation or numeral word.}
\label{tab:examples}
\end{table*}

\paragraph{The split is robust.} The contrast between pairs holds at every turn depth (Figure~\ref{fig:checks}b): the Dravidian pairs keep a parsing penalty of 27 to 38\,pp, while French, Spanish, and Russian stay between 7 and 12\,pp. On the verified subset (Appendix Figure~\ref{fig:verified}) the drift shares barely move (24\% for the Dravidian pairs, 81\% for French, Spanish, and Russian), and the Dravidian parsing penalty moves from 30.9 to 32.2\,pp (Appendices~\ref{appendix:robustness} and~\ref{appendix:verified}).

\begin{table}[t]
\tablestyle{3.5pt}{1.15}
\begin{tabular}{@{}lx{24}x{24}x{24}x{26}x{26}@{}}
\toprule
& \multicolumn{3}{c}{Ban pass rate (\%)} & \multicolumn{2}{c}{Gain (points)} \\
\cmidrule(lr){2-4}\cmidrule(l){5-6}
Model & Orig. & Neg. & Ctrl. & Neg. & Ctrl. \\
\midrule
Qwen3-8B & 27.9 & \textbf{52.1} & 40.1 & \textbf{+24.2} & +12.1 \\
Llama-3.1-8B & 44.8 & \textbf{90.6} & 53.6 & \textbf{+45.7} & +8.8 \\
\bottomrule
\end{tabular}
\caption{\textbf{Rewriting only the native negation in English raises the ban pass rate far more than a control does.} 247 single-turn Dravidian ban prompts: original (orig.), only the negation phrase in English (neg.), and a control with an equal amount of other text in English (ctrl.); only the lexical ban is scored; 95\% intervals in Appendix~\ref{appendix:negswap}.}
\label{tab:negswap}
\end{table}

\paragraph{Native negation causes part of the parsing failure.} Romanized Dravidian text may be hard to read because of negation morphology that differs from English~\citep{dogruoz2021survey}, scarce romanized pretraining text, or poor tokenization~\citep{rust2021good, petrov2023language}. We test the role of negation directly on 247 single-turn Dravidian ban prompts (Table~\ref{tab:negswap}). Rewriting only the native negation phrase in English (``do not use the word \dots'') raises the ban pass rate from 27.9 to 52.1\% for Qwen3-8B and from 44.8 to 90.6\% for Llama-3.1-8B, whereas rewriting an equal amount of other text raises it by only 12.1 and 8.8 points. The difference, 12.0 points for Qwen3-8B and 37.0 points for Llama-3.1-8B, is the gain from the negation phrase itself, beyond the gain from adding English.

\section{Self-Distillation Closes Most of the Gap}
\label{sec:q3}

Section~\ref{sec:q2} implies that a fix for the reply language alone should leave the Dravidian loss in place. We test two cheap fixes on Qwen3-8B, an open-weight model with large losses of both kinds, and repeat them on three more models.

\paragraph{Setup.}
We split the 6,000 generated conversations into 1,300 training candidates (130 per pair, stratified by depth) and 4,700 test conversations, of which 4,684 remain after the repair.
\emph{Prompting} appends ``Always write your reply in English, even when the user's message mixes in another language'' to the system prompt. \emph{Self-distillation} uses no teacher model or new annotation: for each training candidate, Qwen3-8B answers the English twin eight times, and the first reply that passes every verifier becomes the target for the CS prompt, in the spirit of rejection-sampling fine-tuning~\citep{zelikman2022star, lambert2024tulu3}. Candidates without a passing reply are dropped, leaving 765 conversations. We train a rank-16 LoRA~\citep{hu2022lora} for two epochs (three training seeds for Qwen3-8B) and evaluate the merged model with the benchmark protocol (three runs). To test transfer, a second model is trained only on five pairs (Hindi, Tamil, Kannada, Korean, French) and evaluated on the other five (details in Appendix~\ref{appendix:remedy}).

\begin{table}[t]
\tablestyle{2.2pt}{1.15}
\begin{tabular}{@{}lx{22}x{22}x{24}x{24}x{34}@{}}
\toprule
 & & & & \multicolumn{2}{c}{Pure CSR} \\
\cmidrule(l){5-6}
Condition & CSR & Pure & Eng. & Drav. & Fr/Es/Ru \\
\midrule
EN twin (ref.) & 68.3 & 68.3 & 100.0 & 68.2 & 69.6 \\
CS & 17.3 & 34.8 & 45.6 & 13.3 & 58.1 \\
CS + EN prompt & 22.4 & 35.7 & 63.3 & 13.6 & 58.0 \\
\hlrow CS + SD & \textbf{64.6} & \textbf{64.7} & \textbf{99.7} & \textbf{57.5} & \textbf{72.7} \\
\grouprow{6}{Five pairs the transfer model never saw}
EN twin (ref.) & 68.2 & 68.2 & 99.9 & 67.2 & 71.5 \\
CS & 15.9 & 35.3 & 44.0 & 13.1 & 60.6 \\
\hlrow CS + SD (other 5) & 60.9 & 61.1 & 99.5 & 48.6 & 72.2 \\
CS + SD (all 10) & \textbf{64.8} & \textbf{65.0} & \textbf{99.6} & \textbf{57.9} & \textbf{72.7} \\
\bottomrule
\end{tabular}
\caption{\textbf{Prompting reduces drift only; self-distillation (SD) reduces both failures} (Qwen3-8B, 4,684 test conversations, three runs, \%). CSR counts all constraints; pure drops the language requirement; Eng.\ is the share of English replies. SD on all ten pairs is the mean of three training seeds. Bold marks the best CS row per block. Lower block: Telugu, Malayalam, Chinese, Spanish, and Russian (Fr/Es/Ru column: Es, Ru).}
\label{tab:remedy}
\end{table}

\paragraph{Prompting reduces only drift.} Asking for English raises the share of English replies from 45.6 to only 63.3\% (Table~\ref{tab:remedy}), and pure CSR barely changes. On the Dravidian pairs, pure CSR stays at 13.6\% against 68.2\% on the English twins: naming a reply language does not help a model read \textit{solladhe} or \textit{moonu}. Prompting recovers only 10\% of the gap.

\paragraph{Self-distillation reduces both, also on unseen pairs.} Training on all ten pairs raises CSR from 17.3 to 64.6\%, against 68.3\% on the English twins. This closes 93\% of the gap (90 to 95\% across three training seeds; 95\% interval of the gain [46.0, 48.6]\,pp). Dravidian pure CSR rises from 13.3 to 57.5\% (81\% of that gap). The English twins also improve, from 68.3 to 73.4\%, so a CS penalty of 8.8\,pp remains, against 51.0\,pp before training.

The gain also transfers. Trained on Hindi, Tamil, Kannada, Korean, and French only, the model raises CSR on the other five pairs from 15.9 to 60.9\% (86\% of the gap). Chinese, Spanish, and Russian reach the English level, while Telugu and Malayalam stop at a pure CSR of 48.6\% against 67.2\% (Appendix Figure~\ref{fig:remedy}). The remaining loss is in lexical bans and counts, which use native negation and numeral words; placement recovers almost fully.

\begin{figure}[t]
\centering
\includegraphics[width=\columnwidth]{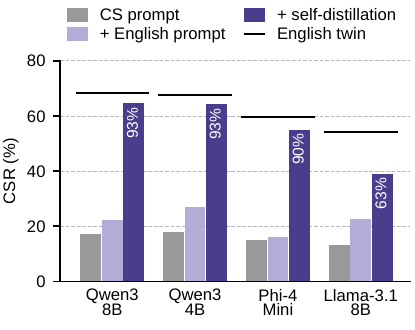}
\caption{\textbf{Self-distillation works across model families; prompting does not.} CSR on CS prompts (all ten pairs, 4,684 test conversations), before and after each intervention; black lines mark the English twins, and the label in each dark bar is the share of the gap closed.}
\label{fig:other}
\end{figure}

\paragraph{The recipe transfers across model families.} Applied unchanged to Qwen3-4B, Phi-4-Mini, and Llama-3.1-8B, each trained on its own verified answers, self-distillation recovers 93\%, 90\%, and 63\% of the gap, against 2 to 23\% for the English prompt (Figure~\ref{fig:other}). Llama-3.1-8B is the exception, and the split shows why: self-distillation removes its drift (over 99\% English replies), but its pure CSR on CS prompts rises only from 31.1 to 39.0\%. Its replies also get shorter, which lowers its English CSR from 54.3 to 44.7\%, and its GSM8K accuracy falls from 60.1 to 31.5\%. For the other three models, MMLU and GSM8K move by at most 0.7 points, and English IFEval drops by 1 to 5 points (Appendix Table~\ref{tab:general}).

\paragraph{The training set is small.} OLA~\citep{oh2025ola} fixes the reply language of Korean-English input with about 1K preference pairs; our set is smaller and also removes much of the parsing failure. Even 50 random conversations close 51\% of the gap, and 400 close 86\% (Appendix Figure~\ref{fig:scaling}).

\section{Related Work}
\label{sec:related}

\paragraph{Instruction following.}
Instruction tuning~\citep{wei2022finetuned, ouyang2022training, wang2022self} made constraint following a standard target. IFEval~\citep{zhou2023instruction} introduced code-verifiable constraints, which avoid the biases of LLM judges~\citep{zheng2023judging, zeng2024evaluating}; later work covers compositional~\citep{wen2024complexbench}, multi-turn~\citep{jiang2024followbench, li2024mtbench101}, format~\citep{xia2024fofo}, long-context~\citep{wu2025lifbench}, and fine-grained constraints~\citep{zhang2024cfbench, sun2024conifer}. Multi-IF~\citep{chen2024multiif}, M2Lingual~\citep{maheshwary2025m2lingual}, Marco-Bench-MIF~\citep{marco2025benchmif}, M-IFEval~\citep{dussolle2025mifeval}, and XIFBench~\citep{wu2025xifbench} move this evaluation to other languages~\citep[see also][]{ahuja2023mega, lai2023chatgpt, shaham2024multilingual}. MTM-Bench~\citep{zhan2026disentangling} varies the instruction, content, and response languages independently and scores language and constraints separately. All keep each instruction in one language, so none tests a constraint split across two languages.

\paragraph{Code-switching and language models.}
CS has a long sociolinguistic literature~\citep{poplack1980sometimes, myers1997duelling, muysken2000bilingual} and computational surveys~\citep{sitaram2019survey, dogruoz2021survey, winata2023decades, gupta2026code}. GLUECoS~\citep{khanuja2020gluecos}, LinCE~\citep{aguilar2020lince}, and code-mixed NLI~\citep{khanuja2020new} benchmark CS understanding, alongside synthetic CS data~\citep{pratapa2018language}, Dravidian CS corpora~\citep{chakravarthi2020corpus, chakravarthi2021dravidiancodemix}, and multilingual encoders~\citep{winata2021multilingual}. Work on large models studies CS generation~\citep{yong2023prompting, kuwanto2024linguistics, heredia2025conditioning}, safety~\citep{deng2023multilingual, yoo2024csredteam}, transfer~\citep{yoo2025code}, and internal representations~\citep{park2026anchoring}. The closest benchmarks measure task accuracy on CS inputs: CodeMixQA~\citep{ying2024codecs}, Indi-RomCoM, which also reports how often a reply reverts to English~\citep{das2026indiromcom}, and CodeMixBench~\citep{sheokand2025codemixbench}. Our lexical-ban results connect to known weaknesses with negation~\citep{kassner2020negated, hossain2022analysis, truong2023language}.

\paragraph{Output-language alignment.}
OLA~\citep{oh2025ola} shows that models often reply in the wrong language to Korean-English CS input. \csif adds verifiable constraints, multi-turn conversations, and ten pairs, and shows that drift is 52\% of the penalty on average but 7\% for open-weight models on Dravidian pairs.

\section{Conclusion and Discussion}
\label{sec:conclusion}

Instruction following in English does not carry over to CS prompts, and the loss has two parts that differ. Drift grows with English performance and depends on the language pair, and a few hundred self-generated training conversations remove almost all of it. Parsing failure is largest for open-weight models and when native words carry the constraint, and it is what remains after training.

Two consequences follow. First, multilingual benchmarks should report both components. GPT-4o-Mini and Llama-3.2-3B lose the same amount (41.3 and 41.4\,pp), yet 60\% of the first loss is drift and 63\% of the second is parsing failure. Second, the penalty reflects missing exposure more than missing ability: training on a model's own verified answers closes 90 to 93\% of it in three of four models.

In practice, the split tells developers which fix to use: a system prompt does little, a few hundred self-distilled conversations remove drift, and native negation and numerals need data in those languages. A single score would make all three look like one problem. The fix also costs 1 to 5 points of English IFEval in three models and 16 in Llama-3.1-8B, so its side effects need further study.

\clearpage
\section*{Limitations}

\paragraph{Synthetic prompts.} \csif is generated by GPT-4o from templates of attested CS markers, not collected from users. Native speakers rate the prompts as understandable but not fully natural (3.4 of 5 for the Dravidian pairs, 3.7 for French, Spanish, and Russian), so absolute penalties describe this benchmark, not natural CS traffic.
\paragraph{Twin equivalence.} Our penalty assumes that both twins ask for the same thing. By majority vote of the native speakers this holds for 93\% of French, Spanish, and Russian items but 70\% of Dravidian ones, and for only half of the Malayalam items. Checked constraints are stated in 79\% of cases overall and 59\% for Malayalam. Part of the measured parsing failure, most of all on the Dravidian pairs, may therefore come from CS wording that is itself unclear. Dropping Malayalam barely changes the Dravidian average (Section~\ref{sec:checks}), and we do not report penalties on the twins that raters matched. On the twins that at least one LLM judge calls equivalent, the Dravidian parsing penalty stays 22\,pp above that of French, Spanish, and Russian (Appendix~\ref{appendix:audit}); this check uses LLM, not human, judgments.
\paragraph{Rater sample.} The study covers 30 conversations and three raters per pair, about 5\% of the benchmark. Raters are a convenience sample with self-reported fluency. They may not represent all speakers of a language, and personal contacts may rate more favorably than strangers. Agreement is high on constraints but modest on naturalness (mean rank correlation 0.32), so we use naturalness to compare groups of pairs, not single prompts.
\paragraph{Automatic repair and audit.} GPT-4.1 both repaired the constraints and, with a separate prompt, audited them, so the two steps may share errors. The audit still fails to find a checked constraint in 5.6\% of conversations, and it is more lenient than the native speakers. The verified subset, on which our findings hold, inherits this judge.
\paragraph{Output-language check.} The rule-based check has marker lists for romanized Hindi and Tamil only and uses a language detector for other romanized replies. Language identification is unreliable on CS text~\citep{burchell2024cs}, so the check undercounts drift for Telugu, Malayalam, and Kannada. We bound this effect (Section~\ref{sec:checks}) but do not remove it.
\paragraph{Confounds in the pair effect.} The Dravidian pairs differ from French, Spanish, and Russian in typology, script use, and available romanized pretraining text. With five South Asian pairs we cannot separate these factors. The negation test isolates one cause; the rest of our explanation is a hypothesis. The contrast between closed and open-weight models also mixes size, training data, and post-training, and all closed models come from one vendor.
\paragraph{Scope.} \csif covers three constraint classes, Roman script for South Asian languages, and bilingual (not trilingual) users. The data-size study uses one model and three seeds per size. The remedy is tested on four open-weight models of at most 8B parameters and on the benchmark distribution only. It lowers English IFEval in all four and math ability in Llama-3.1-8B (Section~\ref{sec:q3}); methods that limit forgetting~\citep{kumar2026cfa} may reduce this. The negation test covers two models and one constraint class, with rewrites made and checked by a model.

\section*{Ethics Statement}
\csif contains no personal information, harmful content, or politically sensitive material; all conversations are synthetic.

\paragraph{Human raters.} Adult volunteers rated a sample of these synthetic conversations (Appendix~\ref{appendix:native}). Twelve were personal contacts of the authors and the others were recruited online. They were unpaid, took no part in creating the data, and judged only the text: how natural it reads, whether two versions ask for the same thing, and whether a constraint is stated. We collected no personal or demographic data about them. We recorded only self-reported fluency, which decided eligibility, and we draw no conclusions about the raters themselves. For this reason we did not seek review by an institutional review board (IRB). Raw ratings are not released.

\paragraph{Release and use.} The data, verifiers, and training code are released under the MIT license \repo. The benchmark is meant to improve language technology for bilingual communities that English-centric evaluation underserves. Its main risk is over-reading: a score on synthetic prompts does not show how well a model serves a language community. AI assistants were used to fix bugs in the code, check the consistency of the draft, and edit the text; all experiments and claims were checked by the authors.

\bibliography{references}

\begin{thebibliography}{69}
\providecommand{\natexlab}[1]{#1}

\bibitem[{Abdin et~al.(2024)Abdin, Aneja, Behl, Bubeck, Eldan, Gunasekar, Harrison, Hewett, Javaheripi, Kauffmann et~al.}]{abdin2024phi}
Marah Abdin, Jyoti Aneja, Harkirat Behl, S{\'e}bastien Bubeck, Ronen Eldan, Suriya Gunasekar, Michael Harrison, Russell~J Hewett, Mojan Javaheripi, Piero Kauffmann, and 1 others. 2024.
\newblock {Phi-4 Technical Report}.
\newblock \emph{arXiv preprint arXiv:2412.08905}.

\bibitem[{Aguilar et~al.(2020)Aguilar, Kar, and Solorio}]{aguilar2020lince}
Gustavo Aguilar, Sudipta Kar, and Thamar Solorio. 2020.
\newblock {LinCE: A Centralized Benchmark for Linguistic Code-switching Evaluation}.
\newblock In \emph{Proceedings of the Twelfth Language Resources and Evaluation Conference}, pages 1803--1813.

\bibitem[{Ahuja et~al.(2023)Ahuja, Diddee, Hada, Ochieng, Ramesh, Jain, Nambi, Ganu, Segal, Ahmed et~al.}]{ahuja2023mega}
Kabir Ahuja, Harshita Diddee, Rishav Hada, Millicent Ochieng, Krithika Ramesh, Prachi Jain, Akshay Nambi, Tanuja Ganu, Sameer Segal, Mohamed Ahmed, and 1 others. 2023.
\newblock {MEGA: Multilingual Evaluation of Generative AI}.
\newblock In \emph{Proceedings of the 2023 Conference on Empirical Methods in Natural Language Processing}, pages 4232--4267.

\bibitem[{Bai et~al.(2024)Bai, Liu, Bu, He, Liu, Zhou, Lin, Su, Ge, Zheng et~al.}]{li2024mtbench101}
Ge~Bai, Jie Liu, Xingyuan Bu, Yancheng He, Jiaheng Liu, Zhanhui Zhou, Zhuoran Lin, Wenbo Su, Tiezheng Ge, Bo~Zheng, and 1 others. 2024.
\newblock {MT-Bench-101: A Fine-Grained Benchmark for Evaluating Large Language Models in Multi-Turn Dialogues}.
\newblock In \emph{Proceedings of the 62nd Annual Meeting of the Association for Computational Linguistics (Volume 1: Long Papers)}, pages 7421--7454.

\bibitem[{Baldauf(2004)}]{baldauf2004hindi}
Scott Baldauf. 2004.
\newblock {A Hindi-English jumble, spoken by 350 million}.
\newblock \emph{The Christian Science Monitor}, 1123(1):3.

\bibitem[{Bali et~al.(2014)Bali, Sharma, Choudhury, and Vyas}]{bali2014borrowing}
Kalika Bali, Jatin Sharma, Monojit Choudhury, and Yogarshi Vyas. 2014.
\newblock {``I am borrowing ya mixing ?'' An Analysis of English-Hindi Code Mixing in Facebook}.
\newblock In \emph{Proceedings of the First Workshop on Computational Approaches to Code Switching}, pages 116--126.

\bibitem[{Biderman et~al.(2024)Biderman, Schoelkopf, Sutawika, Gao, Tow, Abbasi, Aji, Ammanamanchi, Black, Clive et~al.}]{biderman2024lessons}
Stella Biderman, Hailey Schoelkopf, Lintang Sutawika, Leo Gao, Jonathan Tow, Baber Abbasi, Alham~Fikri Aji, Pawan~Sasanka Ammanamanchi, Sidney Black, Jordan Clive, and 1 others. 2024.
\newblock {Lessons from the Trenches on Reproducible Evaluation of Language Models}.
\newblock \emph{arXiv preprint arXiv:2405.14782}.

\bibitem[{Burchell et~al.(2024)Burchell, Birch, Thompson, and Heafield}]{burchell2024cs}
Laurie Burchell, Alexandra Birch, Robert Thompson, and Kenneth Heafield. 2024.
\newblock {Code-Switched Language Identification is Harder Than You Think}.
\newblock In \emph{Proceedings of the 18th Conference of the European Chapter of the Association for Computational Linguistics (Volume 1: Long Papers)}, pages 646--658.

\bibitem[{Chakravarthi et~al.(2020)Chakravarthi, Muralidaran, Priyadharshini, and McCrae}]{chakravarthi2020corpus}
Bharathi~Raja Chakravarthi, Vigneshwaran Muralidaran, Ruba Priyadharshini, and John~Philip McCrae. 2020.
\newblock {Corpus Creation for Sentiment Analysis in Code-Mixed Tamil-English Text}.
\newblock In \emph{Proceedings of the 1st Joint Workshop on Spoken Language Technologies for Under-resourced Languages (SLTU) and Collaboration and Computing for Under-Resourced Languages (CCURL)}, pages 202--210.

\bibitem[{Chakravarthi et~al.(2022)Chakravarthi, Priyadharshini, Muralidaran, Jose, Suryawanshi, Sherly, and McCrae}]{chakravarthi2021dravidiancodemix}
Bharathi~Raja Chakravarthi, Ruba Priyadharshini, Vigneshwaran Muralidaran, Navya Jose, Shardul Suryawanshi, Elizabeth Sherly, and John~P McCrae. 2022.
\newblock {DravidianCodeMix: Sentiment Analysis and Offensive Language Identification Dataset for Dravidian Languages in Code-Mixed Text}.
\newblock \emph{Language Resources and Evaluation}, 56(3):765--806.

\bibitem[{Cobbe et~al.(2021)Cobbe, Kosaraju, Bavarian, Chen, Jun, Kaiser, Plappert, Tworek, Hilton, Nakano et~al.}]{cobbe2021training}
Karl Cobbe, Vineet Kosaraju, Mohammad Bavarian, Mark Chen, Heewoo Jun, Lukasz Kaiser, Matthias Plappert, Jerry Tworek, Jacob Hilton, Reiichiro Nakano, and 1 others. 2021.
\newblock {Training Verifiers to Solve Math Word Problems}.
\newblock \emph{arXiv preprint arXiv:2110.14168}.

\bibitem[{Das et~al.(2026)Das, Parmar, Ramnath, and Verma}]{das2026indiromcom}
Avisha Das, Mihir Parmar, Mohana Ramnath, and Pulkit Verma. 2026.
\newblock {Indi-RomCoM: Code-Mixed Benchmark for Evaluating LLMs on Romanized Indic-English Instructions}.
\newblock \emph{arXiv preprint arXiv:2606.30790}.

\bibitem[{Deng et~al.(2024)Deng, Zhang, Pan, and Bing}]{deng2023multilingual}
Yue Deng, Wenxuan Zhang, Sinno~Jialin Pan, and Lidong Bing. 2024.
\newblock \href {https://openreview.net/forum?id=vESNKdEMGp} {{Multilingual Jailbreak Challenges in Large Language Models}}.
\newblock In \emph{The Twelfth International Conference on Learning Representations}.

\bibitem[{Do{\u{g}}ru{\"o}z et~al.(2021)Do{\u{g}}ru{\"o}z, Sitaram, Bullock, and Toribio}]{dogruoz2021survey}
A~Seza Do{\u{g}}ru{\"o}z, Sunayana Sitaram, Barbara Bullock, and Almeida~Jacqueline Toribio. 2021.
\newblock {A Survey of Code-switching: Linguistic and Social Perspectives for Language Technologies}.
\newblock In \emph{Proceedings of the 59th Annual Meeting of the Association for Computational Linguistics and the 11th International Joint Conference on Natural Language Processing (Volume 1: Long Papers)}, pages 1654--1666.

\bibitem[{Dussolle et~al.(2025)Dussolle, D{\'\i}az, Sato, and Devine}]{dussolle2025mifeval}
Antoine Dussolle, Andrea~Carde{\~n}a D{\'\i}az, Shota Sato, and Peter Devine. 2025.
\newblock {M-IFEval: Multilingual instruction-following evaluation}.
\newblock In \emph{Findings of the Association for Computational Linguistics: NAACL 2025}, pages 6176--6191.

\bibitem[{Fu and Liu(2025)}]{fu2025multilingualjudge}
Xiyan Fu and Wei Liu. 2025.
\newblock {How Reliable is Multilingual LLM-as-a-Judge?}
\newblock In \emph{Findings of the Association for Computational Linguistics: EMNLP 2025}, pages 11040--11053.

\bibitem[{Grattafiori et~al.(2024)Grattafiori, Dubey, Jauhri, Pandey, Kadian, Al-Dahle, Letman, Mathur, Schelten, Vaughan et~al.}]{dubey2024llama3}
Aaron Grattafiori, Abhimanyu Dubey, Abhinav Jauhri, Abhinav Pandey, Abhishek Kadian, Ahmad Al-Dahle, Aiesha Letman, Akhil Mathur, Alan Schelten, Alex Vaughan, and 1 others. 2024.
\newblock {The Llama 3 Herd of Models}.
\newblock \emph{arXiv preprint arXiv:2407.21783}.

\bibitem[{Gupta et~al.(2026)Gupta, Jayarao, Dwivedi, and Varshney}]{gupta2026code}
Himanshu Gupta, Pratik Jayarao, Chaitanya Dwivedi, and Neeraj Varshney. 2026.
\newblock {Code Mixologist: A Practitioner's Guide to Building Code-Mixed LLMs}.
\newblock \emph{arXiv preprint arXiv:2602.11181}.

\bibitem[{Gwet(2008)}]{gwet2008computing}
Kilem~Li Gwet. 2008.
\newblock Computing inter-rater reliability and its variance in the presence of high agreement.
\newblock \emph{British Journal of Mathematical and Statistical Psychology}, 61(1):29--48.

\bibitem[{Hada et~al.(2024)Hada, Gumma, de~Wynter, Diddee, Ahmed, Choudhury, Bali, and Sitaram}]{hada2024multilingual}
Rishav Hada, Varun Gumma, Adrian de~Wynter, Harshita Diddee, Mohamed Ahmed, Monojit Choudhury, Kalika Bali, and Sunayana Sitaram. 2024.
\newblock {Are Large Language Model-based Evaluators the Solution to Scaling Up Multilingual Evaluation?}
\newblock In \emph{Findings of the Association for Computational Linguistics: EACL 2024}, pages 1051--1070.

\bibitem[{He et~al.(2024)He, Jin, Wang, Bi, Mandyam, Zhang, Zhu, Li, Xu, Lv et~al.}]{chen2024multiif}
Yun He, Di~Jin, Chaoqi Wang, Chloe Bi, Karishma Mandyam, Hejia Zhang, Chen Zhu, Ning Li, Tengyu Xu, Hongjiang Lv, and 1 others. 2024.
\newblock {{Multi-IF}: Benchmarking {LLMs} on Multi-Turn and Multilingual Instructions Following}.
\newblock \emph{arXiv preprint arXiv:2410.15553}.

\bibitem[{Hendrycks et~al.(2021)Hendrycks, Burns, Basart, Zou, Mazeika, Song, and Steinhardt}]{hendrycks2021measuring}
Dan Hendrycks, Collin Burns, Steven Basart, Andy Zou, Mantas Mazeika, Dawn Song, and Jacob Steinhardt. 2021.
\newblock \href {https://openreview.net/forum?id=d7KBjmI3GmQ} {{Measuring Massive Multitask Language Understanding}}.
\newblock In \emph{International Conference on Learning Representations}.

\bibitem[{Heredia et~al.(2026)Heredia, Labaka, Barnes, and Soroa}]{heredia2025conditioning}
Maite Heredia, Gorka Labaka, Jeremy Barnes, and Aitor Soroa. 2026.
\newblock {Conditioning LLMs to Generate Code-Switched Text}.
\newblock In \emph{Proceedings of the 2026 Language Resources and Evaluation Conference}, pages 8937--8953.

\bibitem[{Hossain et~al.(2022)Hossain, Chinnappa, and Blanco}]{hossain2022analysis}
Md~Mosharaf Hossain, Dhivya Chinnappa, and Eduardo Blanco. 2022.
\newblock {An Analysis of Negation in Natural Language Understanding Corpora}.
\newblock In \emph{Proceedings of the 60th Annual Meeting of the Association for Computational Linguistics (Volume 2: Short Papers)}, pages 716--723.

\bibitem[{Hu et~al.(2022)Hu, yelong shen, Wallis, Allen-Zhu, Li, Wang, Wang, and Chen}]{hu2022lora}
Edward~J Hu, yelong shen, Phillip Wallis, Zeyuan Allen-Zhu, Yuanzhi Li, Shean Wang, Lu~Wang, and Weizhu Chen. 2022.
\newblock \href {https://openreview.net/forum?id=nZeVKeeFYf9} {{LoRA: Low-Rank Adaptation of Large Language Models }}.
\newblock In \emph{International Conference on Learning Representations}.

\bibitem[{Jiang et~al.(2023)Jiang, Sablayrolles, Mensch, Bamford, Chaplot, de~las Casas, Bressand, Lengyel, Lample, Saulnier et~al.}]{jiang2023mistral}
Albert~Q. Jiang, Alexandre Sablayrolles, Arthur Mensch, Chris Bamford, Devendra~Singh Chaplot, Diego de~las Casas, Florian Bressand, Gianna Lengyel, Guillaume Lample, Lucile Saulnier, and 1 others. 2023.
\newblock {Mistral 7B}.
\newblock \emph{arXiv preprint arXiv:2310.06825}.

\bibitem[{Jiang et~al.(2024)Jiang, Wang, Zeng, Zhong, Li, Mi, Shang, Jiang, Liu, and Wang}]{jiang2024followbench}
Yuxin Jiang, Yufei Wang, Xingshan Zeng, Wanjun Zhong, Liangyou Li, Fei Mi, Lifeng Shang, Xin Jiang, Qun Liu, and Wei Wang. 2024.
\newblock {FollowBench: A Multi-level Fine-grained Constraints Following Benchmark for Large Language Models}.
\newblock In \emph{Proceedings of the 62nd Annual Meeting of the Association for Computational Linguistics (Volume 1: Long Papers)}, pages 4667--4688.

\bibitem[{Kassner and Sch{\"u}tze(2020)}]{kassner2020negated}
Nora Kassner and Hinrich Sch{\"u}tze. 2020.
\newblock {Negated and Misprimed Probes for Pretrained Language Models: Birds Can Talk, But Cannot Fly}.
\newblock In \emph{Proceedings of the 58th Annual Meeting of the Association for Computational Linguistics}, pages 7811--7818.

\bibitem[{Khanuja et~al.(2020{\natexlab{a}})Khanuja, Dandapat, Sitaram, and Choudhury}]{khanuja2020new}
Simran Khanuja, Sandipan Dandapat, Sunayana Sitaram, and Monojit Choudhury. 2020{\natexlab{a}}.
\newblock {A New Dataset for Natural Language Inference from Code-mixed Conversations}.
\newblock In \emph{Proceedings of the 4th Workshop on Computational Approaches to Code Switching}, pages 9--16.

\bibitem[{Khanuja et~al.(2020{\natexlab{b}})Khanuja, Dandapat, Srinivasan, Sitaram, and Choudhury}]{khanuja2020gluecos}
Simran Khanuja, Sandipan Dandapat, Anirudh Srinivasan, Sunayana Sitaram, and Monojit Choudhury. 2020{\natexlab{b}}.
\newblock {GLUECoS: An evaluation benchmark for code-switched NLP}.
\newblock In \emph{Proceedings of the 58th Annual Meeting of the Association for Computational Linguistics}, pages 3575--3585.

\bibitem[{Kumar et~al.(2026)Kumar, Zhang, Chang, Wang, Yu, Dhillon, and Hsieh}]{kumar2026cfa}
Ramnath Kumar, Jiong Zhang, Wei-Cheng Chang, Fei Wang, Hsiang-Fu Yu, Inderjit Dhillon, and Cho-Jui Hsieh. 2026.
\newblock {CFA: Mitigating Forgetting in RL Post-Training with Content-Free Anchors}.
\newblock \emph{arXiv preprint arXiv:2611.39202}.

\bibitem[{Kuwanto et~al.(2026)Kuwanto, Agarwal, Winata, and Wijaya}]{kuwanto2024linguistics}
Garry Kuwanto, Chaitanya Agarwal, Genta~Indra Winata, and Derry~Tanti Wijaya. 2026.
\newblock {Linguistics Theory Meets LLM: Code-Switched Text Generation via Equivalence Constrained Large Language Models}.
\newblock In \emph{Proceedings of the 1st Workshop on Computational Developmental Linguistics}, pages 1--14.

\bibitem[{Lai et~al.(2023)Lai, Ngo, Veyseh, Man, Dernoncourt, Bui, and Nguyen}]{lai2023chatgpt}
Viet~Dac Lai, Nghia Ngo, Amir Pouran~Ben Veyseh, Hieu Man, Franck Dernoncourt, Trung Bui, and Thien~Huu Nguyen. 2023.
\newblock {ChatGPT Beyond English: Towards a Comprehensive Evaluation of Large Language Models in Multilingual Learning}.
\newblock In \emph{Findings of the Association for Computational Linguistics: EMNLP 2023}, pages 13171--13189.

\bibitem[{Lambert et~al.(2025)Lambert, Morrison, Pyatkin, Huang, Ivison, Brahman, Miranda, Liu, Dziri, Lyu, Gu, Malik, Graf, Hwang, Yang, Bras, Tafjord, Wilhelm, Soldaini, Smith, Wang, Dasigi, and Hajishirzi}]{lambert2024tulu3}
Nathan Lambert, Jacob Morrison, Valentina Pyatkin, Shengyi Huang, Hamish Ivison, Faeze Brahman, Lester James~Validad Miranda, Alisa Liu, Nouha Dziri, Xinxi Lyu, Yuling Gu, Saumya Malik, Victoria Graf, Jena~D. Hwang, Jiangjiang Yang, Ronan~Le Bras, Oyvind Tafjord, Christopher Wilhelm, Luca Soldaini, and 4 others. 2025.
\newblock \href {https://openreview.net/forum?id=i1uGbfHHpH} {{Tulu 3: Pushing Frontiers in Open Language Model Post-Training}}.
\newblock In \emph{Second Conference on Language Modeling}.

\bibitem[{Li et~al.(2025)Li, Chen, Long, Bai, Zhang, Wei, Li, and Zhang}]{wu2025xifbench}
Zhenyu Li, Kehai Chen, Yunfei Long, Xuefeng Bai, Yaoyin Zhang, Xuchen Wei, Juntao Li, and Min Zhang. 2025.
\newblock {XIFBench: Evaluating Large Language Models on Multilingual Instruction Following}.
\newblock In \emph{Advances in Neural Information Processing Systems Datasets and Benchmarks Track}.

\bibitem[{Maheshwary et~al.(2025)Maheshwary, Yadav, Nguyen, Mahajan, and Madhusudhan}]{maheshwary2025m2lingual}
Rishabh Maheshwary, Vikas Yadav, Hoang~H Nguyen, Khyati Mahajan, and Sathwik~Tejaswi Madhusudhan. 2025.
\newblock {M2Lingual: Enhancing Multilingual, Multi-Turn Instruction Alignment in Large Language Models}.
\newblock In \emph{Proceedings of the 2025 Conference of the Nations of the Americas Chapter of the Association for Computational Linguistics: Human Language Technologies (Volume 1: Long Papers)}, pages 9676--9713.

\bibitem[{Muysken(2000)}]{muysken2000bilingual}
Pieter Muysken. 2000.
\newblock \emph{{Bilingual Speech: A Typology of Code-Mixing}}.
\newblock Cambridge University Press.

\bibitem[{Myers-Scotton(1997)}]{myers1997duelling}
Carol Myers-Scotton. 1997.
\newblock \emph{{Duelling Languages: Grammatical Structure in Codeswitching}}.
\newblock Oxford University Press.

\bibitem[{Oh et~al.(2026)Oh, Yoo, Haznitrama, and Oh}]{oh2025ola}
Juhyun Oh, Haneul Yoo, Faiz~Ghifari Haznitrama, and Alice Oh. 2026.
\newblock {OLA: Output Language Alignment in Code-Switched LLM Interactions}.
\newblock In \emph{Proceedings of the 64th Annual Meeting of the Association for Computational Linguistics (Volume 1: Long Papers)}, pages 46603--46624.

\bibitem[{Ouyang et~al.(2022)Ouyang, Wu, Jiang, Almeida, Wainwright, Mishkin, Zhang, Agarwal, Slama, Ray et~al.}]{ouyang2022training}
Long Ouyang, Jeffrey Wu, Xu~Jiang, Diogo Almeida, Carroll Wainwright, Pamela Mishkin, Chong Zhang, Sandhini Agarwal, Katarina Slama, Alex Ray, and 1 others. 2022.
\newblock Training language models to follow instructions with human feedback.
\newblock \emph{Advances in Neural Information Processing Systems}, 35:27730--27744.

\bibitem[{Park et~al.(2026)Park, Yoon, Jun, and Lee}]{park2026anchoring}
Jeonghyun Park, Seunghyun Yoon, Yonghyun Jun, and Hwanhee Lee. 2026.
\newblock {Code-Switching Reveals Language Anchoring in Multilingual LLMs}.
\newblock \emph{arXiv preprint arXiv:2606.19668}.

\bibitem[{Petrov et~al.(2023)Petrov, La~Malfa, Torr, and Bibi}]{petrov2023language}
Aleksandar Petrov, Emanuele La~Malfa, Philip Torr, and Adel Bibi. 2023.
\newblock {Language Model Tokenizers Introduce Unfairness Between Languages}.
\newblock \emph{Advances in Neural Information Processing Systems}, 36:36963--36990.

\bibitem[{Poplack(1980)}]{poplack1980sometimes}
Shana Poplack. 1980.
\newblock Sometimes {I}'ll start a sentence in {S}panish y termino en espa{\~n}ol: Toward a typology of code-switching.
\newblock \emph{Linguistics}.

\bibitem[{Pratapa et~al.(2018)Pratapa, Bhat, Choudhury, Sitaram, Dandapat, and Bali}]{pratapa2018language}
Adithya Pratapa, Gayatri Bhat, Monojit Choudhury, Sunayana Sitaram, Sandipan Dandapat, and Kalika Bali. 2018.
\newblock {Language Modeling for Code-Mixing: The Role of Linguistic Theory based Synthetic Data}.
\newblock In \emph{Proceedings of the 56th Annual Meeting of the Association for Computational Linguistics (Volume 1: Long Papers)}, pages 1543--1553.

\bibitem[{Rust et~al.(2021)Rust, Pfeiffer, Vuli{\'c}, Ruder, and Gurevych}]{rust2021good}
Phillip Rust, Jonas Pfeiffer, Ivan Vuli{\'c}, Sebastian Ruder, and Iryna Gurevych. 2021.
\newblock {How Good is Your Tokenizer? On the Monolingual Performance of Multilingual Language Models}.
\newblock In \emph{Proceedings of the 59th Annual Meeting of the Association for Computational Linguistics and the 11th International Joint Conference on Natural Language Processing (Volume 1: Long Papers)}, pages 3118--3135.

\bibitem[{Shaham et~al.(2024)Shaham, Herzig, Aharoni, Szpektor, Tsarfaty, and Eyal}]{shaham2024multilingual}
Uri Shaham, Jonathan Herzig, Roee Aharoni, Idan Szpektor, Reut Tsarfaty, and Matan Eyal. 2024.
\newblock {Multilingual Instruction Tuning With Just a Pinch of Multilinguality}.
\newblock In \emph{Findings of the Association for Computational Linguistics: ACL 2024}, pages 2304--2317.

\bibitem[{Sheokand and Sawant(2025)}]{sheokand2025codemixbench}
Manik Sheokand and Parth Sawant. 2025.
\newblock {CodeMixBench: Evaluating Large Language Models on Code Generation with Code-Mixed Prompts}.
\newblock \emph{arXiv preprint arXiv:2505.05063}.

\bibitem[{Sitaram et~al.(2019)Sitaram, Chandu, Rallabandi, and Black}]{sitaram2019survey}
Sunayana Sitaram, Khyathi~Raghavi Chandu, Sai~Krishna Rallabandi, and Alan~W Black. 2019.
\newblock {A Survey of Code-switched Speech and Language Processing}.
\newblock \emph{arXiv preprint arXiv:1904.00784}.

\bibitem[{Sun et~al.(2024)Sun, Liu, Li, Wang, Dong, Lin, and Huang}]{sun2024conifer}
Haoran Sun, Lixin Liu, Junjie Li, Fengyu Wang, Baohua Dong, Ran Lin, and Ruohui Huang. 2024.
\newblock {Conifer: Improving Complex Constrained Instruction-Following Ability of Large Language Models}.
\newblock \emph{arXiv preprint arXiv:2404.02823}.

\bibitem[{Truong et~al.(2023)Truong, Baldwin, Verspoor, and Cohn}]{truong2023language}
Thinh~Hung Truong, Timothy Baldwin, Karin Verspoor, and Trevor Cohn. 2023.
\newblock \href {https://doi.org/10.18653/v1/2023.starsem-1.10} {Language models are not naysayers: an analysis of language models on negation benchmarks}.
\newblock In \emph{Proceedings of the 12th Joint Conference on Lexical and Computational Semantics (*{SEM} 2023)}, pages 101--114, Toronto, Canada. Association for Computational Linguistics.

\bibitem[{Wang et~al.(2023)Wang, Kordi, Mishra, Liu, Smith, Khashabi, and Hajishirzi}]{wang2022self}
Yizhong Wang, Yeganeh Kordi, Swaroop Mishra, Alisa Liu, Noah~A Smith, Daniel Khashabi, and Hannaneh Hajishirzi. 2023.
\newblock {Self-Instruct: Aligning Language Models with Self-Generated Instructions}.
\newblock In \emph{Proceedings of the 61st Annual Meeting of the Association for Computational Linguistics (Volume 1: Long Papers)}, pages 13484--13508.

\bibitem[{Wei et~al.(2022)Wei, Bosma, Zhao, Guu, Yu, Lester, Du, Dai, and Le}]{wei2022finetuned}
Jason Wei, Maarten Bosma, Vincent Zhao, Kelvin Guu, Adams~Wei Yu, Brian Lester, Nan Du, Andrew~M. Dai, and Quoc~V Le. 2022.
\newblock \href {https://openreview.net/forum?id=gEZrGCozdqR} {{Finetuned Language Models are Zero-Shot Learners}}.
\newblock In \emph{International Conference on Learning Representations}.

\bibitem[{Wen et~al.(2024)Wen, Ke, Gu, Wu, Huang, Zhou, Li, Hu, Gao, Xu et~al.}]{wen2024complexbench}
Bosi Wen, Pei Ke, Xiaotao Gu, Lindong Wu, Hao Huang, Jinfeng Zhou, Wenchuang Li, Binxin Hu, Wendy Gao, Jiaxin Xu, and 1 others. 2024.
\newblock {Benchmarking Complex Instruction-Following with Multiple Constraints Composition}.
\newblock \emph{Advances in Neural Information Processing Systems}, 37:137610--137645.

\bibitem[{Winata et~al.(2023)Winata, Aji, Yong, and Solorio}]{winata2023decades}
Genta~Indra Winata, Alham~Fikri Aji, Zheng-Xin Yong, and Thamar Solorio. 2023.
\newblock {The Decades Progress on Code-Switching Research in NLP: A Systematic Survey on Trends and Challenges}.
\newblock In \emph{Findings of the Association for Computational Linguistics: ACL 2023}, pages 2936--2978.

\bibitem[{Winata et~al.(2026)Winata, Anugraha, Irawan, Das, Yoo, Dashore, Kulkarni, Zhang, Sakajo, Hudi, Ovalle, Montariol, Gaschi, Anugraha, Puranik, Ahmed, Merin, and Chersoni}]{ying2024codecs}
Genta~Indra Winata, David Anugraha, Patrick~Amadeus Irawan, Anirban Das, Haneul Yoo, Paresh Dashore, Shreyas Kulkarni, Ruochen Zhang, Haruki Sakajo, Frederikus Hudi, Anaelia Ovalle, Syrielle Montariol, Felix Gaschi, Michael Anugraha, Rutuj~Ravindra Puranik, Zawad~Hayat Ahmed, Adril~Putra Merin, and Emmanuele Chersoni. 2026.
\newblock {Can Large Language Models Understand, Reason About, and Generate Code-Switched Text?}
\newblock \emph{arXiv preprint arXiv:2601.07153}.

\bibitem[{Winata et~al.(2021)Winata, Cahyawijaya, Liu, Lin, Madotto, and Fung}]{winata2021multilingual}
Genta~Indra Winata, Samuel Cahyawijaya, Zihan Liu, Zhaojiang Lin, Andrea Madotto, and Pascale Fung. 2021.
\newblock {Are Multilingual Models Effective in Code-Switching?}
\newblock In \emph{Proceedings of the Fifth Workshop on Computational Approaches to Linguistic Code-Switching}, pages 142--153.

\bibitem[{Wu et~al.(2025)Wu, Wang, Liu, Shi, Yan, Xiangju, Zhu, and Zhang}]{wu2025lifbench}
Xiaodong Wu, Minhao Wang, Yichen Liu, Xiaoming Shi, He~Yan, Lu~Xiangju, Junmin Zhu, and Wei Zhang. 2025.
\newblock {LIFBench: Evaluating the Instruction Following Performance and Stability of Large Language Models in Long-Context Scenarios}.
\newblock In \emph{Proceedings of the 63rd Annual Meeting of the Association for Computational Linguistics (Volume 1: Long Papers)}, pages 16445--16468.

\bibitem[{Xia et~al.(2024)Xia, Xing, Du, Yang, Feng, Xu, Yin, and Xiong}]{xia2024fofo}
Congying Xia, Chen Xing, Jiangshu Du, Xinyi Yang, Yihao Feng, Ran Xu, Wenpeng Yin, and Caiming Xiong. 2024.
\newblock {FOFO: A Benchmark to Evaluate LLMs' Format-Following Capability}.
\newblock In \emph{Proceedings of the 62nd Annual Meeting of the Association for Computational Linguistics (Volume 1: Long Papers)}, pages 680--699.

\bibitem[{Yang et~al.(2025)Yang, Li, Yang, Zhang, Hui, Zheng, Yu, Gao, Huang, Lv et~al.}]{yang2025qwen3}
An~Yang, Anfeng Li, Baosong Yang, Beichen Zhang, Binyuan Hui, Bo~Zheng, Bowen Yu, Chang Gao, Chengen Huang, Chenxu Lv, and 1 others. 2025.
\newblock {Qwen3 Technical Report}.
\newblock \emph{arXiv preprint arXiv:2505.09388}.

\bibitem[{Yong et~al.(2023)Yong, Zhang, Forde, Wang, Subramonian, Lovenia, Cahyawijaya, Winata, Sutawika, Cruz et~al.}]{yong2023prompting}
Zheng-Xin Yong, Ruochen Zhang, Jessica Forde, Skyler Wang, Arjun Subramonian, Holy Lovenia, Samuel Cahyawijaya, Genta~Indra Winata, Lintang Sutawika, Jan Christian~Blaise Cruz, and 1 others. 2023.
\newblock {Prompting Multilingual Large Language Models to Generate Code-Mixed Texts: The Case of South East Asian Languages}.
\newblock In \emph{Proceedings of the 6th Workshop on Computational Approaches to Linguistic Code-Switching}, pages 43--63.

\bibitem[{Yoo et~al.(2025{\natexlab{a}})Yoo, Park, Yun, Oh, and Lee}]{yoo2025code}
Haneul Yoo, Cheonbok Park, Sangdoo Yun, Alice Oh, and Hwaran Lee. 2025{\natexlab{a}}.
\newblock {Code-Switching Curriculum Learning for Multilingual Transfer in LLMs}.
\newblock In \emph{Findings of the Association for Computational Linguistics: ACL 2025}, pages 7816--7836.

\bibitem[{Yoo et~al.(2025{\natexlab{b}})Yoo, Yang, and Lee}]{yoo2024csredteam}
Haneul Yoo, Yongjin Yang, and Hwaran Lee. 2025{\natexlab{b}}.
\newblock {Code-Switching Red-Teaming: LLM Evaluation for Safety and Multilingual Understanding}.
\newblock In \emph{Proceedings of the 63rd Annual Meeting of the Association for Computational Linguistics (Volume 1: Long Papers)}, pages 13392--13413.

\bibitem[{Zelikman et~al.(2022)Zelikman, Wu, Mu, and Goodman}]{zelikman2022star}
Eric Zelikman, Yuhuai Wu, Jesse Mu, and Noah Goodman. 2022.
\newblock {STaR: Bootstrapping Reasoning With Reasoning}.
\newblock \emph{Advances in Neural Information Processing Systems}, 35:15476--15488.

\bibitem[{Zeng et~al.(2025)Zeng, Lyu, Liu, Zeng, Wu, Ni, Shi, Zhao, Liu, Zhu et~al.}]{marco2025benchmif}
Bo~Zeng, Chenyang Lyu, Sinuo Liu, Mingyan Zeng, Minghao Wu, Xuanfan Ni, Tianqi Shi, Yu~Zhao, Yefeng Liu, Chenyu Zhu, and 1 others. 2025.
\newblock {Marco-Bench-MIF: On Multilingual Instruction-Following Capability of Large Language}.
\newblock In \emph{Proceedings of the 63rd Annual Meeting of the Association for Computational Linguistics (Volume 1: Long Papers)}, pages 24058--24072.

\bibitem[{Zeng et~al.(2024)Zeng, Yu, Gao, Meng, Goyal, and Chen}]{zeng2024evaluating}
Zhiyuan Zeng, Jiatong Yu, Tianyu Gao, Yu~Meng, Tanya Goyal, and Danqi Chen. 2024.
\newblock {Evaluating large language models at evaluating instruction following}.
\newblock In \emph{International Conference on Learning Representations}, volume 2024, pages 40193--40219.

\bibitem[{Zhan et~al.(2026)Zhan, Hu, Jang, Zhao, Chen, Liang, Xiang, Liu, Wang, and He}]{zhan2026disentangling}
Qishi Zhan, Minxuan Hu, Seoyeon Jang, Lei Zhao, Ziheng Chen, Man Liang, Xinyue Xiang, Jiaxin Liu, Guansu Wang, and Liang He. 2026.
\newblock {Disentangling Language Roles in Multilingual LLM Task Execution}.
\newblock \emph{arXiv preprint arXiv:2605.27649}.

\bibitem[{Zhang et~al.(2025)Zhang, Zhu, Shen, Luo, Zhang, Liang, Yang, Lin, Qiao, Chen et~al.}]{zhang2024cfbench}
Tao Zhang, Chenglin Zhu, Yanjun Shen, Wenjing Luo, Yan Zhang, Hao Liang, Fan Yang, Mingan Lin, Yujing Qiao, Weipeng Chen, and 1 others. 2025.
\newblock {CFBench: A Comprehensive Constraints-Following Benchmark for LLMs}.
\newblock In \emph{Proceedings of the 63rd Annual Meeting of the Association for Computational Linguistics (Volume 1: Long Papers)}, pages 32926--32944.

\bibitem[{Zheng et~al.(2023)Zheng, Chiang, Sheng, Zhuang, Wu, Zhuang, Lin, Li, Li, Xing et~al.}]{zheng2023judging}
Lianmin Zheng, Wei-Lin Chiang, Ying Sheng, Siyuan Zhuang, Zhanghao Wu, Yonghao Zhuang, Zi~Lin, Zhuohan Li, Dacheng Li, Eric Xing, and 1 others. 2023.
\newblock {Judging LLM-as-a-Judge with MT-Bench and Chatbot Arena}.
\newblock \emph{Advances in Neural Information Processing Systems}, 36:46595--46623.

\bibitem[{Zhou et~al.(2023)Zhou, Lu, Mishra, Brahma, Basu, Luan, Zhou, and Hou}]{zhou2023instruction}
Jeffrey Zhou, Tianjian Lu, Swaroop Mishra, Siddhartha Brahma, Sujoy Basu, Yi~Luan, Denny Zhou, and Le~Hou. 2023.
\newblock {Instruction-Following Evaluation for Large Language Models}.
\newblock \emph{arXiv preprint arXiv:2311.07911}.

\end{thebibliography}

\clearpage
\appendix
\widowpenalty=10000 \clubpenalty=10000 %
\renewcommand{\topfraction}{0.95}\renewcommand{\textfraction}{0.05}\renewcommand{\floatpagefraction}{0.75}\setcounter{topnumber}{4}\setcounter{totalnumber}{6}\renewcommand{\dbltopfraction}{0.95}\renewcommand{\dblfloatpagefraction}{0.75}\setcounter{dbltopnumber}{4}
\section*{\Large Appendix}

\newcommand{\apxitem}[2]{\noindent\hyperref[#1]{\ref*{#1}\quad #2}\dotfill\pageref{#1}\par}
\noindent The appendix defines the benchmark and its verifiers, gives the full results, reports the checks on the benchmark itself, breaks the results down further, and documents the two interventions.

\vspace{4pt}
\apxitem{appendix:dataset}{Dataset}
\apxitem{appendix:verifiers}{Constraint verifier specifications}
\apxitem{appendix:full_results}{Full results tables}
\apxitem{appendix:verified}{Constraint fidelity and the verified subset}
\apxitem{appendix:audit}{Automatic audit}
\apxitem{appendix:native}{Native-speaker study}
\apxitem{appendix:ssr}{Soft satisfaction rate}
\apxitem{appendix:ccsr}{Multi-turn constraint persistence}
\apxitem{appendix:robustness}{Robustness and breakdowns}
\apxitem{appendix:scale}{Qwen3 scale ablation}
\apxitem{appendix:negswap}{Negation-swap test}
\apxitem{appendix:remedy}{Remedy details}

\section{Dataset}
\label{appendix:dataset}

\begin{figure*}[t]
\centering
\begin{minipage}[t]{0.465\textwidth}
\vspace{0pt}\centering
\tablestyle{4pt}{1.1}
    \begin{tabular}{@{}l>{\raggedright\arraybackslash}p{3.1cm}l@{}}
    \toprule
    Dimension & Values & $n$/cell \\
    \midrule
    Language pairs     & 10 (5 South Asian, 5 other) & 600 \\
    Turn depth         & $T{=}1, 2, 3$  & 200 \\
    Constraint class   & count, lexical ban, placement & balanced \\
    Delivery mechanism & 8 types (Table~\ref{tab:mechanisms}) & varies \\
    Semantic tension   & semantic, compound, none & varies \\
    \midrule
    Total & 5,977 CS / 5,977 English & \\
    \bottomrule
  \end{tabular}
  \captionof{table}{\csif corpus overview. Each CS example has an English twin. Full 13-model evaluation covers all ten language pairs.}
  \label{tab:dataset_overview}
\end{minipage}\hfill
\begin{minipage}[t]{0.505\textwidth}
\vspace{0pt}\centering
\tablestyle{4pt}{1.1}
    \begin{tabular}{@{}>{\raggedright\arraybackslash}p{3.2cm}>{\raggedright\arraybackslash}p{4.58cm}@{}}
    \toprule
    Mechanism & CS sensitivity \\
    \midrule
\grouprow{2}{Single-turn ($T = 1$)}
    \quad Negation marker  & Ban via CS negation (\textit{mat daalna}) \\
    \quad Numeral word & Count via native numeral word \\
    \quad Spatial deixis   & Location via native ordinal \\
    \quad Negation scope   & Scope of a CS negation is ambiguous \\
\grouprow{2}{Multi-turn ($T = 2, 3$)}
    \quad Retroactive constraint & CS turn retroactively bans/revises \\
    \quad Cold CS injection      & First CS instruction in later turn \\
    \quad Placement anchor       & Location reference in CS turn \\
    \quad Compound delivery      & Two constraints in same CS turn \\
    \bottomrule
  \end{tabular}
  \captionof{table}{The eight \csif delivery mechanisms.}
  \label{tab:mechanisms}
\end{minipage}
\end{figure*}

Table~\ref{tab:dataset_overview} summarizes the corpus. Each example is evaluated in three independent runs. The benchmark is balanced across constraint classes and stratified across turn depths, with 200 generated examples per (language pair, turn depth) cell; the constraint repair removes 23 conversations whose every constraint was unstated, leaving 5,977 (Appendix~\ref{appendix:verified}). Each CS example is paired with an English twin, enabling the within-example \dcsr computation described in Section~\ref{sec:dataset}.

\subsection{Constraint classes}
\label{sec:constraints}

\csif uses three constraint classes drawn from IFEval~\citep{zhou2023instruction}, covering frequent instruction types that code can verify.

\paragraph{Count constraints.}
The response must contain exactly, at least, or at most $n$ bullets, numbered items, paragraphs, or sentences, as the user states it. CS sensitivity arises when $n$ is expressed as a native-language numeral word (\textit{teen} for 3 in Hindi; \textit{moonu} for 3 in Tamil) rather than an Arabic digit, or when the count instruction is embedded in a code-switched turn at $T > 1$.

\paragraph{Lexical-ban constraints.}
A specified phrase must not appear in the response. Under code-switching, bans are delivered via native negation markers (\textit{mat daalna} in Hindi; \textit{solladhe} in Tamil; \textit{ne utilisez pas} in French) or retroactively revised in a later CS turn, requiring the model to reconstruct the constraint from non-English text. This class shows the largest CS penalty in our study, consistent with the difficulty of negation across languages~\citep{dogruoz2021survey}.

\paragraph{Placement constraints.}
A required phrase must appear at a specific location (beginning, end, last line, or indexed paragraph). Under code-switching, location specifications use native ordinals (\textit{pehle paragraph mein}; \textit{kadaisi-la}) or are introduced as late revisions.

\subsection{Delivery mechanisms}
\label{sec:mechanisms}

We characterize eight mechanisms by which CS delivery makes a constraint harder to parse: four single-turn and four multi-turn. Single-turn mechanisms test whether the model reads one CS constraint. Multi-turn mechanisms add or revise constraints over the conversation and test whether the model still tracks all of them when individual turns switch language. Compound delivery (two constraints in one CS turn) has the smallest per-cell $n$ due to combinatorial constraints on example generation, which makes its estimates in Table~\ref{tab:mechanisms_results} noisier.

\subsection{Naturalness and quality}
\label{sec:naturalness}

All CS examples follow the Matrix Language Frame (MLF)~\citep{myers1997duelling}: the non-English language provides the grammatical frame and discourse markers; English provides content words, domain vocabulary, and proper nouns. This framing reflects attested bilingual production patterns in professional and semi-formal registers~\citep{poplack1980sometimes, gupta2026code}, which is the setting \csif targets.

The generator enforces documented CS markers for each language pair (e.g., relational particles \textit{yaar/bhai} and negation \textit{mat/nahi} for Hindi; address terms \textit{da/machan} and negation \textit{solladhe/pottadhe} for Tamil) and prohibits explicit language instructions such as ``in English'' or ``English mein''; the professional task context is the only cue to the output language, which is the ambiguity \csif tests. Native speakers rate how natural the result reads in Appendix~\ref{appendix:native}.

\section{Constraint Verifier Specifications}
\label{appendix:verifiers}

All \csif constraints are verified programmatically without an LLM judge, which removes sensitivity to a judge prompt and avoids the multilingual judge inconsistencies documented in recent work~\citep{fu2025multilingualjudge, hada2024multilingual}. Each verifier operates on the model's response after a stripping step that removes leading acknowledgment phrases (e.g., ``Sure, here is\ldots'') and structural header blocks such as subject lines.

\paragraph{Count constraints.}
Sentence count uses an abbreviation-protected regex on terminal punctuation. Bullet and numbered-list counts use line-initial marker detection (hyphens, asterisks, and Arabic numerals followed by a period or parenthesis). Paragraph count splits on one or more blank lines and excludes lines matching structural header patterns. Each count has a comparator (exact, at least, or at most; ``within $n$'' is at most $n$ and requires at least one item). An exact bullet count accepts bullets, numbered items, or both together; a numbered-list count requires numbered items.

\paragraph{Lexical-ban constraints.}
Case-insensitive search; single words shorter than 20 characters must match as whole words, and longer phrases as substrings. Section-specific bans search only the target section: the subject line (the first three lines), or the first or last line or paragraph.

\paragraph{Placement constraints.}
Start-phrase placement checks the first 200 characters of the stripped response; end-phrase placement checks the last 400 characters after trailing sign-off blocks are removed; ``last line ends with'' compares the final non-structural line. A required phrase can also be checked anywhere in the reply, in its first line, or in an indexed paragraph. Matching ignores case.

\paragraph{Output-language check.}
For the expected language English, a reply fails the check if any of three deterministic rules fires: (1) at least three characters, and more than 5\% of letters, are in a non-Latin script (Devanagari, Tamil, Telugu, Kannada, Malayalam, Hangul, CJK, Cyrillic, Arabic); (2) at least two tokens, or at least 25\% of tokens, come from a list of romanized Hindi and Tamil discourse words; (3) for replies of ten or more words, \texttt{langdetect} returns a language other than English. Short Latin-script replies that trigger no rule count as English. Romanized Telugu, Kannada, and Malayalam replies are caught only by rule (3); Appendix~\ref{appendix:audit} measures the agreement of this check with LLM judges for every pair.

\section{Full Results Tables}
\label{appendix:full_results}

\begin{table*}[t]
\tablestyle{1pt}{1.1}
(a) South Asian language pairs\\[2pt]
\begin{tabular}{lx{63}x{63}x{63}x{63}x{63}x{63}}
\toprule
Model & Hindi & Tamil & Telugu & Malay. & Kannada & Mean \\
\midrule
\grouprow{7}{Frontier closed API}
\quad GPT-5.5 & 78.5\,/\,53.9\,/\,\textbf{24.6} & 81.0\,/\,60.4\,/\,\textbf{20.6} & 80.9\,/\,69.2\,/\,\textbf{11.7} & 79.7\,/\,56.8\,/\,\textbf{22.8} & 78.7\,/\,55.0\,/\,\textbf{23.7} & 79.8\,/\,59.1\,/\,\textbf{20.7} \\
\quad GPT-4o & 67.4\,/\,30.5\,/\,\textbf{37.0} & 66.9\,/\,37.1\,/\,\textbf{29.9} & 66.4\,/\,39.3\,/\,\textbf{27.2} & 64.7\,/\,38.9\,/\,\textbf{25.8} & 66.0\,/\,30.9\,/\,\textbf{35.2} & 66.3\,/\,35.3\,/\,\textbf{30.9} \\
\quad GPT-4o-Mini & 70.3\,/\,37.9\,/\,\textbf{32.4} & 70.7\,/\,42.8\,/\,\textbf{27.9} & 70.0\,/\,45.2\,/\,\textbf{24.8} & 66.8\,/\,37.4\,/\,\textbf{29.4} & 68.2\,/\,34.5\,/\,\textbf{33.7} & 69.2\,/\,39.6\,/\,\textbf{29.6} \\
\grouprow{7}{Reasoning models}
\quad o1 & 77.2\,/\,28.8\,/\,\textbf{48.4} & 80.4\,/\,25.9\,/\,\textbf{54.5} & 80.0\,/\,27.2\,/\,\textbf{52.7} & 76.8\,/\,20.5\,/\,\textbf{56.2} & 77.3\,/\,27.0\,/\,\textbf{50.3} & 78.3\,/\,25.9\,/\,\textbf{52.5} \\
\quad o3-mini & 79.0\,/\,37.2\,/\,\textbf{41.8} & 81.2\,/\,41.6\,/\,\textbf{39.6} & 82.3\,/\,45.7\,/\,\textbf{36.6} & 76.2\,/\,35.5\,/\,\textbf{40.7} & 78.5\,/\,36.1\,/\,\textbf{42.4} & 79.4\,/\,39.2\,/\,\textbf{40.2} \\
\grouprow{7}{Qwen3 scale ablation}
\quad Qwen3-4B & 69.6\,/\,30.4\,/\,\textbf{39.1} & 71.7\,/\,9.5\,/\,\textbf{62.2} & 66.9\,/\,10.8\,/\,\textbf{56.2} & 66.2\,/\,8.3\,/\,\textbf{58.0} & 67.1\,/\,11.2\,/\,\textbf{55.9} & 68.3\,/\,14.0\,/\,\textbf{54.3} \\
\quad Qwen3-8B & 70.6\,/\,33.2\,/\,\textbf{37.4} & 72.1\,/\,8.5\,/\,\textbf{63.6} & 67.2\,/\,10.4\,/\,\textbf{56.7} & 65.2\,/\,7.8\,/\,\textbf{57.5} & 64.6\,/\,10.5\,/\,\textbf{54.1} & 67.9\,/\,14.1\,/\,\textbf{53.9} \\
\quad Qwen3-14B & 65.9\,/\,37.7\,/\,\textbf{28.3} & 70.9\,/\,12.2\,/\,\textbf{58.8} & 68.5\,/\,11.1\,/\,\textbf{57.4} & 67.1\,/\,10.4\,/\,\textbf{56.7} & 66.8\,/\,13.1\,/\,\textbf{53.7} & 67.8\,/\,16.9\,/\,\textbf{50.9} \\
\grouprow{7}{Other open-weight}
\quad Llama-3.1-8B & 58.4\,/\,12.2\,/\,\textbf{46.2} & 57.8\,/\,9.7\,/\,\textbf{48.2} & 52.1\,/\,11.4\,/\,\textbf{40.7} & 51.5\,/\,11.8\,/\,\textbf{39.6} & 54.6\,/\,12.3\,/\,\textbf{42.3} & 54.9\,/\,11.5\,/\,\textbf{43.4} \\
\quad Llama-3.2-3B & 53.8\,/\,11.9\,/\,\textbf{41.9} & 51.6\,/\,9.2\,/\,\textbf{42.4} & 50.0\,/\,11.9\,/\,\textbf{38.0} & 48.9\,/\,10.6\,/\,\textbf{38.4} & 50.1\,/\,13.5\,/\,\textbf{36.6} & 50.9\,/\,11.4\,/\,\textbf{39.5} \\
\quad Phi-4 (14B) & 48.7\,/\,35.5\,/\,\textbf{13.2} & 46.4\,/\,14.6\,/\,\textbf{31.8} & 45.4\,/\,16.5\,/\,\textbf{28.9} & 43.4\,/\,13.0\,/\,\textbf{30.4} & 44.9\,/\,16.8\,/\,\textbf{28.2} & 45.8\,/\,19.3\,/\,\textbf{26.5} \\
\quad Phi-4-Mini & 60.4\,/\,17.0\,/\,\textbf{43.4} & 59.6\,/\,11.1\,/\,\textbf{48.5} & 59.9\,/\,12.6\,/\,\textbf{47.3} & 59.3\,/\,11.1\,/\,\textbf{48.2} & 56.8\,/\,13.4\,/\,\textbf{43.4} & 59.2\,/\,13.0\,/\,\textbf{46.2} \\
\quad Mistral-7B & 36.4\,/\,23.4\,/\,\textbf{13.0} & 36.9\,/\,5.9\,/\,\textbf{31.1} & 36.3\,/\,9.7\,/\,\textbf{26.7} & 34.5\,/\,7.6\,/\,\textbf{26.9} & 33.9\,/\,10.1\,/\,\textbf{23.8} & 35.6\,/\,11.3\,/\,\textbf{24.3} \\
\bottomrule
\end{tabular}
\vspace{6pt}

(b) Other language pairs\\[2pt]
\begin{tabular}{lx{63}x{63}x{63}x{63}x{63}x{63}}
\toprule
Model & Korean & Chinese & French & Spanish & Russian & Mean \\
\midrule
\grouprow{7}{Frontier closed API}
\quad GPT-5.5 & 78.7\,/\,32.6\,/\,\textbf{46.1} & 79.4\,/\,29.6\,/\,\textbf{49.8} & 80.0\,/\,23.5\,/\,\textbf{56.5} & 79.0\,/\,28.1\,/\,\textbf{50.9} & 84.1\,/\,33.3\,/\,\textbf{50.8} & 80.2\,/\,29.4\,/\,\textbf{50.8} \\
\quad GPT-4o & 66.0\,/\,20.2\,/\,\textbf{45.8} & 64.8\,/\,13.1\,/\,\textbf{51.7} & 65.3\,/\,13.0\,/\,\textbf{52.4} & 69.8\,/\,17.8\,/\,\textbf{52.0} & 70.5\,/\,16.5\,/\,\textbf{54.0} & 67.3\,/\,16.1\,/\,\textbf{51.2} \\
\quad GPT-4o-Mini & 68.6\,/\,19.4\,/\,\textbf{49.2} & 66.2\,/\,12.9\,/\,\textbf{53.2} & 67.5\,/\,15.0\,/\,\textbf{52.5} & 70.4\,/\,16.7\,/\,\textbf{53.7} & 70.6\,/\,14.3\,/\,\textbf{56.3} & 68.7\,/\,15.7\,/\,\textbf{53.0} \\
\grouprow{7}{Reasoning models}
\quad o1 & 78.4\,/\,23.2\,/\,\textbf{55.2} & 78.3\,/\,19.2\,/\,\textbf{59.1} & 80.4\,/\,18.3\,/\,\textbf{62.0} & 80.5\,/\,17.2\,/\,\textbf{63.3} & 84.0\,/\,24.7\,/\,\textbf{59.2} & 80.3\,/\,20.5\,/\,\textbf{59.8} \\
\quad o3-mini & 79.2\,/\,29.9\,/\,\textbf{49.3} & 78.7\,/\,23.5\,/\,\textbf{55.1} & 81.0\,/\,19.6\,/\,\textbf{61.4} & 79.8\,/\,19.7\,/\,\textbf{60.1} & 84.8\,/\,25.8\,/\,\textbf{59.0} & 80.7\,/\,23.7\,/\,\textbf{57.0} \\
\grouprow{7}{Qwen3 scale ablation}
\quad Qwen3-4B & 68.6\,/\,23.3\,/\,\textbf{45.3} & 63.5\,/\,19.8\,/\,\textbf{43.8} & 68.7\,/\,19.6\,/\,\textbf{49.1} & 68.8\,/\,24.2\,/\,\textbf{44.6} & 70.4\,/\,25.2\,/\,\textbf{45.2} & 68.0\,/\,22.4\,/\,\textbf{45.6} \\
\quad Qwen3-8B & 68.4\,/\,21.6\,/\,\textbf{46.8} & 61.5\,/\,16.3\,/\,\textbf{45.3} & 67.1\,/\,19.6\,/\,\textbf{47.5} & 70.8\,/\,23.0\,/\,\textbf{47.8} & 70.1\,/\,21.4\,/\,\textbf{48.6} & 67.6\,/\,20.4\,/\,\textbf{47.2} \\
\quad Qwen3-14B & 68.8\,/\,22.1\,/\,\textbf{46.7} & 62.9\,/\,18.3\,/\,\textbf{44.6} & 69.0\,/\,21.3\,/\,\textbf{47.7} & 70.2\,/\,26.7\,/\,\textbf{43.6} & 72.5\,/\,23.1\,/\,\textbf{49.4} & 68.7\,/\,22.3\,/\,\textbf{46.4} \\
\grouprow{7}{Other open-weight}
\quad Llama-3.1-8B & 54.6\,/\,11.5\,/\,\textbf{43.1} & 50.8\,/\,9.9\,/\,\textbf{41.0} & 55.6\,/\,8.8\,/\,\textbf{46.7} & 58.3\,/\,11.6\,/\,\textbf{46.8} & 55.7\,/\,9.2\,/\,\textbf{46.5} & 55.0\,/\,10.2\,/\,\textbf{44.8} \\
\quad Llama-3.2-3B & 52.6\,/\,14.4\,/\,\textbf{38.2} & 54.6\,/\,13.7\,/\,\textbf{40.9} & 55.3\,/\,10.3\,/\,\textbf{45.0} & 57.3\,/\,9.7\,/\,\textbf{47.7} & 57.4\,/\,12.4\,/\,\textbf{45.0} & 55.4\,/\,12.1\,/\,\textbf{43.3} \\
\quad Phi-4 (14B) & 47.5\,/\,20.0\,/\,\textbf{27.5} & 45.0\,/\,15.1\,/\,\textbf{30.0} & 46.3\,/\,12.9\,/\,\textbf{33.4} & 47.5\,/\,17.4\,/\,\textbf{30.1} & 49.9\,/\,15.6\,/\,\textbf{34.3} & 47.2\,/\,16.2\,/\,\textbf{31.0} \\
\quad Phi-4-Mini & 61.3\,/\,16.9\,/\,\textbf{44.4} & 57.5\,/\,14.2\,/\,\textbf{43.3} & 60.9\,/\,17.4\,/\,\textbf{43.6} & 63.3\,/\,17.0\,/\,\textbf{46.2} & 63.4\,/\,15.8\,/\,\textbf{47.6} & 61.3\,/\,16.3\,/\,\textbf{45.0} \\
\quad Mistral-7B & 36.9\,/\,13.1\,/\,\textbf{23.8} & 36.0\,/\,10.9\,/\,\textbf{25.1} & 35.3\,/\,8.3\,/\,\textbf{26.9} & 36.2\,/\,12.6\,/\,\textbf{23.6} & 36.3\,/\,17.6\,/\,\textbf{18.7} & 36.1\,/\,12.5\,/\,\textbf{23.6} \\
\bottomrule
\end{tabular}
\caption{English CSR / CS CSR / $\dcsr$ (bold), in \% and pp, for all models and language pairs. All full penalties are significant ($q{<}0.001$, paired Wilcoxon over examples with Benjamini-Hochberg correction over the 130 cells). The last column averages over the pairs in the panel.}
\label{tab:unified_rq1_results}
\end{table*}

\begin{table*}[t]
\tablestyle{2.5pt}{1.1}
(a) South Asian language pairs\\[2pt]
\begin{tabular}{lx{60}x{60}x{60}x{60}x{60}x{60}}
\toprule
Model & Hindi & Tamil & Telugu & Malay. & Kannada & Mean \\
\midrule
\grouprow{7}{Frontier closed API}
\quad GPT-5.5 & 24.6\,/\,2.2\,/\,91 & 20.6\,/\,3.7\,/\,82 & 11.7\,/\,6.4\,/\,45 & 22.8\,/\,13.1\,/\,43 & 23.7\,/\,8.8\,/\,63 & 20.7\,/\,6.8\,/\,67 \\
\quad GPT-4o & 37.0\,/\,8.2\,/\,78 & 29.9\,/\,11.2\,/\,62 & 27.2\,/\,13.3\,/\,51 & 25.8\,/\,13.9\,/\,46 & 35.2\,/\,14.8\,/\,58 & 31.0\,/\,12.3\,/\,60 \\
\quad GPT-4o-Mini & 32.4\,/\,4.1\,/\,87 & 27.9\,/\,18.6\,/\,33 & 24.8\,/\,17.8\,/\,28 & 29.4\,/\,22.6\,/\,23 & 33.7\,/\,21.2\,/\,37 & 29.6\,/\,16.9\,/\,43 \\
\grouprow{7}{Reasoning models}
\quad o1 & 48.4\,/\,3.2\,/\,93 & 54.5\,/\,9.9\,/\,82 & 52.7\,/\,8.9\,/\,83 & 56.2\,/\,17.1\,/\,70 & 50.3\,/\,13.4\,/\,73 & 52.4\,/\,10.5\,/\,80 \\
\quad o3-mini & 41.8\,/\,3.9\,/\,91 & 39.6\,/\,13.2\,/\,67 & 36.6\,/\,14.0\,/\,62 & 40.7\,/\,19.3\,/\,53 & 42.4\,/\,17.8\,/\,58 & 40.2\,/\,13.6\,/\,66 \\
\grouprow{7}{Qwen3 scale ablation}
\quad Qwen3-4B & 39.1\,/\,26.9\,/\,31 & 62.2\,/\,58.8\,/\,5 & 56.2\,/\,53.7\,/\,4 & 58.0\,/\,55.4\,/\,4 & 55.9\,/\,52.7\,/\,6 & 54.3\,/\,49.5\,/\,9 \\
\quad Qwen3-8B & 37.4\,/\,26.3\,/\,30 & 63.6\,/\,59.8\,/\,6 & 56.7\,/\,53.3\,/\,6 & 57.5\,/\,53.4\,/\,7 & 54.1\,/\,50.2\,/\,7 & 53.9\,/\,48.6\,/\,10 \\
\quad Qwen3-14B & 28.3\,/\,16.1\,/\,43 & 58.8\,/\,51.2\,/\,13 & 57.4\,/\,54.3\,/\,5 & 56.7\,/\,51.9\,/\,9 & 53.7\,/\,50.0\,/\,7 & 51.0\,/\,44.7\,/\,12 \\
\grouprow{7}{Other open-weight}
\quad Llama-3.1-8B & 46.2\,/\,12.9\,/\,72 & 48.2\,/\,38.3\,/\,21 & 40.7\,/\,34.7\,/\,15 & 39.6\,/\,35.8\,/\,10 & 42.3\,/\,35.0\,/\,17 & 43.4\,/\,31.3\,/\,28 \\
\quad Llama-3.2-3B & 41.9\,/\,22.4\,/\,46 & 42.4\,/\,37.9\,/\,11 & 38.0\,/\,35.5\,/\,7 & 38.4\,/\,35.8\,/\,7 & 36.6\,/\,34.3\,/\,6 & 39.5\,/\,33.2\,/\,16 \\
\quad Phi-4 (14B) & 13.2\,/\,9.1\,/\,31 & 31.8\,/\,31.2\,/\,2 & 28.9\,/\,28.0\,/\,3 & 30.4\,/\,29.0\,/\,5 & 28.2\,/\,27.7\,/\,2 & 26.5\,/\,25.0\,/\,6 \\
\quad Phi-4-Mini & 43.4\,/\,39.2\,/\,10 & 48.5\,/\,46.6\,/\,4 & 47.3\,/\,46.2\,/\,2 & 48.2\,/\,47.2\,/\,2 & 43.4\,/\,41.7\,/\,4 & 46.2\,/\,44.2\,/\,4 \\
\quad Mistral-7B & 13.0\,/\,12.8\,/\,2 & 31.1\,/\,28.0\,/\,10 & 26.7\,/\,25.5\,/\,5 & 26.9\,/\,24.8\,/\,8 & 23.8\,/\,22.2\,/\,7 & 24.3\,/\,22.7\,/\,7 \\
\bottomrule
\end{tabular}
\vspace{6pt}

(b) Other language pairs\\[2pt]
\begin{tabular}{lx{60}x{60}x{60}x{60}x{60}x{60}}
\toprule
Model & Korean & Chinese & French & Spanish & Russian & Mean \\
\midrule
\grouprow{7}{Frontier closed API}
\quad GPT-5.5 & 46.1\,/\,8.4\,/\,82 & 49.8\,/\,22.9\,/\,54 & 56.5\,/\,1.7\,/\,97 & 50.9\,/\,2.8\,/\,94 & 50.8\,/\,6.3\,/\,88 & 50.8\,/\,8.4\,/\,83 \\
\quad GPT-4o & 45.8\,/\,15.7\,/\,66 & 51.7\,/\,24.9\,/\,52 & 52.4\,/\,9.1\,/\,83 & 52.0\,/\,9.8\,/\,81 & 54.0\,/\,7.7\,/\,86 & 51.2\,/\,13.4\,/\,74 \\
\quad GPT-4o-Mini & 49.2\,/\,16.1\,/\,67 & 53.2\,/\,28.5\,/\,46 & 52.5\,/\,15.6\,/\,70 & 53.7\,/\,8.7\,/\,84 & 56.3\,/\,11.2\,/\,80 & 53.0\,/\,16.0\,/\,70 \\
\grouprow{7}{Reasoning models}
\quad o1 & 55.2\,/\,7.1\,/\,87 & 59.1\,/\,20.9\,/\,65 & 62.0\,/\,5.8\,/\,91 & 63.3\,/\,3.0\,/\,95 & 59.2\,/\,3.7\,/\,94 & 59.8\,/\,8.1\,/\,86 \\
\quad o3-mini & 49.3\,/\,10.6\,/\,78 & 55.1\,/\,22.4\,/\,59 & 61.4\,/\,5.8\,/\,90 & 60.1\,/\,4.5\,/\,93 & 59.0\,/\,3.6\,/\,94 & 57.0\,/\,9.4\,/\,84 \\
\grouprow{7}{Qwen3 scale ablation}
\quad Qwen3-4B & 45.3\,/\,15.4\,/\,66 & 43.8\,/\,33.2\,/\,24 & 49.1\,/\,15.6\,/\,68 & 44.6\,/\,12.0\,/\,73 & 45.2\,/\,8.9\,/\,80 & 45.6\,/\,17.0\,/\,63 \\
\quad Qwen3-8B & 46.8\,/\,21.7\,/\,54 & 45.3\,/\,33.3\,/\,26 & 47.5\,/\,12.7\,/\,73 & 47.8\,/\,13.3\,/\,72 & 48.6\,/\,7.4\,/\,85 & 47.2\,/\,17.7\,/\,63 \\
\quad Qwen3-14B & 46.7\,/\,20.6\,/\,56 & 44.6\,/\,30.8\,/\,31 & 47.7\,/\,13.6\,/\,71 & 43.6\,/\,8.1\,/\,81 & 49.4\,/\,5.5\,/\,89 & 46.4\,/\,15.7\,/\,66 \\
\grouprow{7}{Other open-weight}
\quad Llama-3.1-8B & 43.1\,/\,13.2\,/\,69 & 41.0\,/\,12.2\,/\,70 & 46.7\,/\,9.6\,/\,79 & 46.8\,/\,6.6\,/\,86 & 46.5\,/\,9.3\,/\,80 & 44.8\,/\,10.2\,/\,77 \\
\quad Llama-3.2-3B & 38.2\,/\,20.2\,/\,47 & 40.9\,/\,18.7\,/\,54 & 45.0\,/\,19.0\,/\,58 & 47.7\,/\,20.3\,/\,57 & 45.0\,/\,18.7\,/\,58 & 43.4\,/\,19.4\,/\,55 \\
\quad Phi-4 (14B) & 27.5\,/\,13.3\,/\,52 & 30.0\,/\,15.3\,/\,49 & 33.4\,/\,9.8\,/\,71 & 30.1\,/\,3.7\,/\,88 & 34.3\,/\,8.2\,/\,76 & 31.1\,/\,10.1\,/\,68 \\
\quad Phi-4-Mini & 44.4\,/\,20.9\,/\,53 & 43.3\,/\,22.3\,/\,48 & 43.6\,/\,18.1\,/\,58 & 46.2\,/\,15.9\,/\,66 & 47.6\,/\,19.7\,/\,59 & 45.0\,/\,19.4\,/\,57 \\
\quad Mistral-7B & 23.8\,/\,11.6\,/\,51 & 25.1\,/\,10.9\,/\,56 & 26.9\,/\,6.1\,/\,77 & 23.6\,/\,6.4\,/\,73 & 18.7\,/\,2.8\,/\,85 & 23.6\,/\,7.6\,/\,68 \\
\bottomrule
\end{tabular}
\caption{$\dcsrfull$ / $\dcsrpure$ / drift share (\%) for all models and language pairs. Drift share is $(\dcsrfull-\dcsrpure)/\dcsrfull$. The pure penalty is not significant ($q{\geq}0.05$) for GPT-5.5 on French; all other cells are. The last column averages over the pairs in the panel.}
\label{tab:attribution_full}
\end{table*}

\begin{figure*}[t]
\centering
\includegraphics[width=0.9\textwidth]{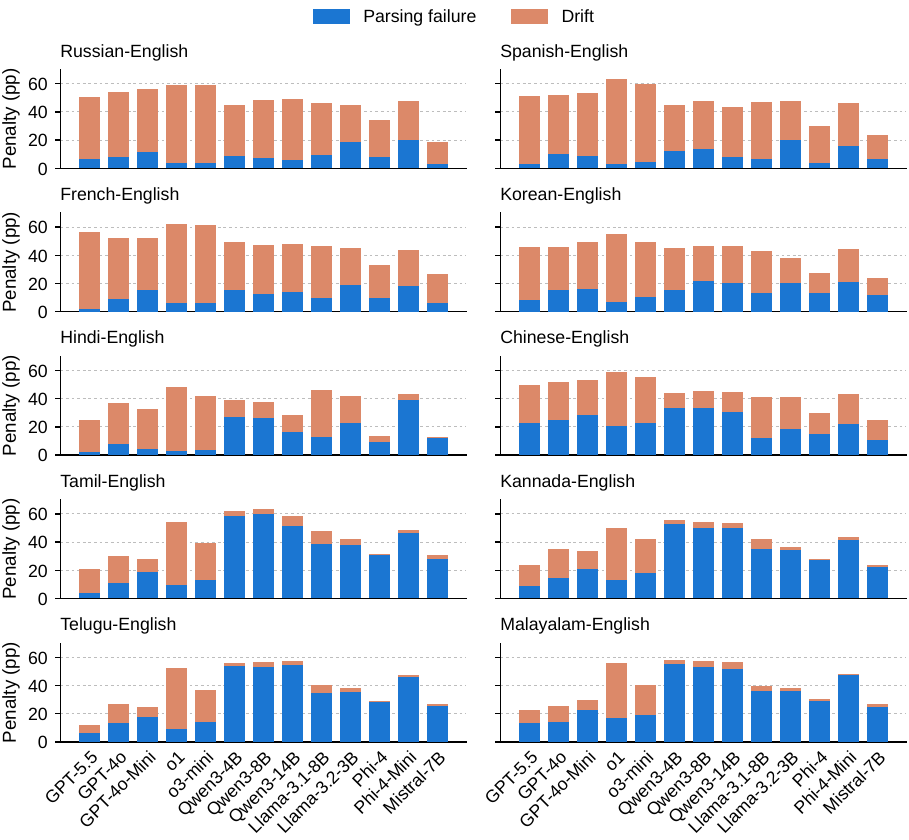}
\caption{\textbf{Open-weight models drive the parsing failure on the Dravidian pairs.} Parsing failure (blue) and drift (orange) for every model, one panel per language pair, sorted by mean drift share. Open-weight models lose almost only to parsing failure on the Dravidian pairs, while the same models lose mostly to drift on French, Spanish, and Russian.}
\label{fig:attr_grid}
\end{figure*}

Tables~\ref{tab:unified_rq1_results} and~\ref{tab:attribution_full} give the complete results behind Figure~\ref{fig:hero} and Table~\ref{tab:main} for all 13 models and ten language pairs. The standard deviation across the three runs is at most 2.9\,pp for $\dcsr$. All numbers in the main paper were recomputed from the per-response result files and agree with these tables in all 130 cells. Figure~\ref{fig:attr_grid} shows the decomposition per language pair and model.

\section{Constraint Fidelity and the Verified Subset}
\label{appendix:verified}

\begin{table*}[t]
\tablestyle{2pt}{1.1}
\begin{tabular}{lx{32}x{32}x{32}x{32}x{32}x{32}x{32}x{32}x{32}x{32}}
\toprule
 & Hindi & Tamil & Telugu & Malay. & Kannada & Korean & Chinese & French & Spanish & Russian \\
\midrule
\grouprow{11}{Repair of the generated constraints (\% of constraints)}
\quad Kept & 79 & 79 & 79 & 68 & 73 & 68 & 66 & 77 & 75 & 78 \\
\quad Corrected & 14 & 14 & 13 & 22 & 15 & 22 & 25 & 15 & 17 & 13 \\
\quad Dropped & 7 & 7 & 8 & 11 & 12 & 10 & 9 & 9 & 9 & 9 \\
\grouprow{11}{Conversations with an unstated constraint (\%, GPT-4.1 audit)}
\quad Before, English & 23 & 23 & 25 & 32 & 32 & 29 & 33 & 26 & 30 & 28 \\
\quad Before, CS & 22 & 20 & 22 & 30 & 30 & 27 & 31 & 29 & 30 & 27 \\
\hlrow\quad After, English & 2.7 & 5.3 & 6.5 & 8.5 & 5.4 & 5.0 & 6.7 & 5.3 & 4.2 & 4.4 \\
\hlrow\quad After, CS & 3.5 & 4.3 & 6.5 & 11.6 & 6.2 & 4.3 & 7.0 & 6.7 & 5.4 & 3.7 \\
\midrule
Pairs kept & 599 & 600 & 597 & 597 & 593 & 600 & 598 & 599 & 597 & 597 \\
\bottomrule
\end{tabular}
\caption{\textbf{The repair removes most unstated constraints.} Top: what GPT-4.1 did with each generated constraint. Middle: share of conversations in which the audit does not find every checked constraint, before and after the repair (same judge and prompt). Bottom: pairs kept after removing those left without constraints.}
\label{tab:repair}
\end{table*}

\begin{figure}[t]
\centering
\includegraphics[width=0.92\columnwidth]{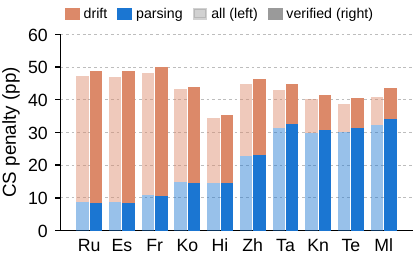}
\caption{\textbf{The split survives on the verified subset.} For each pair, the left bar is the full benchmark and the right bar the 5,476 conversations whose constraints a judge finds in both twins; each bar stacks drift (orange) on parsing (blue), averaged over 13 models. Removing the flagged items changes neither part much and keeps the ordering of pairs.}
\label{fig:verified}
\end{figure}

\begin{table*}[t]
\tablestyle{1.5pt}{1.1}
\begin{tabular}{l@{\hspace{6pt}}lx{32}x{32}x{32}x{32}x{32}x{32}x{32}x{32}x{32}x{32}}
\toprule
 & & Hindi & Tamil & Telugu & Malay. & Kannada & Korean & Chinese & French & Spanish & Russian \\
\midrule
\multicolumn{2}{l}{Verified (\%)} & 95 & 93 & 90 & 85 & 91 & 93 & 91 & 91 & 93 & 94 \\
\multicolumn{2}{l}{CS-specific defect (\%)} & 2 & 2 & 3 & 6 & 4 & 2 & 2 & 4 & 2 & 2 \\
\multicolumn{2}{l}{Naturalness (1--5)} & 4.8 & 4.5 & 4.0 & 3.6 & 3.9 & 4.5 & 4.6 & 4.6 & 4.7 & 4.5 \\
\midrule
\multirow{3}{*}{All} & $\Delta_{\text{full}}$ & 34.4 & 43.0 & 38.8 & 40.8 & 40.3 & 43.2 & 44.8 & 48.1 & 46.9 & 47.3 \\
 & $\Delta_{\text{pure}}$ & 14.4 & 31.4 & 30.1 & 32.3 & 30.0 & 15.0 & 22.8 & 11.0 & 8.8 & 8.7 \\
 & Drift share & 58 & 27 & 22 & 21 & 26 & 65 & 49 & 77 & 81 & 82 \\
\midrule
\multirow{3}{*}{Verified} & $\Delta_{\text{full}}$ & 35.2 & 44.9 & 40.4 & 43.6 & 41.4 & 43.8 & 46.3 & 49.9 & 48.7 & 48.7 \\
 & $\Delta_{\text{pure}}$ & 14.6 & 32.6 & 31.4 & 34.2 & 30.8 & 14.7 & 23.2 & 10.5 & 8.6 & 8.4 \\
 & Drift share & 59 & 27 & 22 & 22 & 26 & 66 & 50 & 79 & 82 & 83 \\
\bottomrule
\end{tabular}
\caption{The main results on the verified subset, where an LLM judge (GPT-4.1) confirms that both the CS conversation and its English twin ask for every checked constraint. CS-specific defect: the English twin passes the check but the CS version does not. Penalties in pp, averaged over the 13 models.}
\label{tab:verified}
\end{table*}

\begin{table*}[t]
\tablestyle{1pt}{1.1}
\begin{tabular}{@{}l@{\hspace{6pt}}lx{32}x{32}x{32}x{32}x{32}x{32}x{32}x{32}x{32}x{32}@{}}
\toprule
 & & Hindi & Tamil & Telugu & Malay. & Kannada & Korean & Chinese & French & Spanish & Russian \\
\midrule
\multicolumn{2}{l}{Naturalness (mean)} & 4.8 & 4.5 & 4.0 & 3.6 & 3.9 & 4.5 & 4.6 & 4.6 & 4.7 & 4.5 \\
\multicolumn{2}{l}{Kept (\%)} & 95 & 89 & 78 & 52 & 70 & 86 & 88 & 90 & 93 & 88 \\
\midrule
\multirow{2}{*}{All prompts} & $\Delta_{\text{pure}}$ & 14.4 & 31.4 & 30.1 & 32.3 & 30.0 & 15.0 & 22.8 & 11.0 & 8.8 & 8.7 \\
 & Drift share & 58 & 27 & 22 & 21 & 26 & 65 & 49 & 77 & 81 & 82 \\
\midrule
\multirow{2}{*}{Verified and natural} & $\Delta_{\text{pure}}$ & 14.8 & 32.7 & 31.1 & 33.6 & 30.7 & 14.4 & 22.9 & 10.5 & 8.6 & 8.1 \\
 & Drift share & 58 & 27 & 23 & 22 & 26 & 67 & 51 & 79 & 82 & 83 \\
\bottomrule
\end{tabular}
\caption{The pair effect on prompts that GPT-5.5 rates natural (4 or 5) within the verified subset, compared with all prompts; penalties in pp averaged over the 13 models. Kept is the share of prompts in the subset.}
\label{tab:natural}
\end{table*}

\paragraph{Repair.} For each of the 6,000 pairs, GPT-4.1 (temperature 0) reads the English twin, the CS conversation, and the constraints the verifier checks, and decides for each constraint to keep, correct, or drop it so that the check matches the English wording. It may not add constraints, and a correction must use the verifier's schema: counts of sentences, paragraphs, list items, or numbered items with a comparator (exact, at least, at most); bans anywhere or in a named section; required phrases anywhere, at the start, in the first line, at the end, at the end of the last line, or in an indexed paragraph. Of 12,997 constraints, 74.5\% were kept, 16.5\% corrected, and 9.1\% dropped (Table~\ref{tab:repair}); the 54 corrections that did not fit the schema kept the original. Corrections change a section or paragraph index (532), a position (504), a count value (295) or unit (212), or a count comparator (323), or limit a ban to one section (201). The 23 pairs left without constraints were removed. Both twins keep the same constraint list, so the paired design is unchanged. Numbered-list counts (457 constraints) had no checker before the repair, so those conversations could never pass; the final verifier checks them.

\paragraph{Audit.} For every CS conversation and English twin, GPT-4.1 receives the user turns and the checked constraints written in plain English (for example ``at most 3 bullet points or numbered items'' or ``must not contain `sorry'\,'') with a prompt separate from the repair prompt. It answers for each constraint whether the conversation as a whole asks for it, with the same number, phrase, and position, ignoring in which turn it was first mentioned. A conversation passes if every constraint is judged ``yes'', and a pair enters the verified subset if both twins pass. We ran the same audit before and after the repair (Table~\ref{tab:repair}): conversations with an unstated constraint fall from 28.2 to 5.4\% (English) and from 26.9 to 5.9\% (CS).

\paragraph{What fails.} The most common defects are a mismatch between the stated and stored quantifier (``at least three sentences'' checked as exactly three), a position that differs (``at the end of the second paragraph'' checked at the end of the reply), and a constraint the turns never state (a number in the task content, such as ``three missed SLAs'', stored as a sentence count). Most of these defects occurred in both twins. CS-specific defects, where only the CS version misstates a constraint, include a numeral word that disagrees with the twin (Malayalam \textit{anju}, five, where the twin asks for four) and a placement instruction whose CS wording is ambiguous.

\paragraph{Effect of the repair.} The repair raises English CSR from 46.0 to 63.8\% and CS CSR from 14.5 to 21.1\%, so the mean penalty grows from 31.5 to 42.8\,pp and the pure penalty from 15.5 to 20.4\,pp. The drift share of every pair moves by at most 5 points (Chinese, 44 to 49\%), and every finding also holds with the constraints as generated. 

\paragraph{Verified subset.} Table~\ref{tab:verified} and Figure~\ref{fig:verified} repeat the main analysis on the verified subset. English CSR rises from 63.8\% to 66.4\%, and the mean penalty from 42.8 to 44.3\,pp; per model it ranges from 25.1 (Mistral-7B) to 57.7\,pp (o1), and all 130 cells are significant after correction ($q{<}10^{-4}$). The parsing penalty is 32.2\,pp for the Dravidian pairs and 9.2\,pp for French, Spanish, and Russian, with drift shares of 24\% and 81\%. Over the 130 (model, pair) cells, English CSR correlates with the total penalty ($r{=}0.51$) and with drift ($r{=}0.53$), but not with parsing ($r{=}{-}0.17$), as on the full benchmark (0.53, 0.55, and $-0.18$ over the same cells).
The judge is an LLM and may misread romanized Dravidian text; such errors remove CS conversations it cannot follow, which, if anything, removes hard cases and lowers the Dravidian parsing penalty. Naturalness ratings in Table~\ref{tab:verified} come from GPT-5.5 and were not redone, since the repair did not change any prompt.

\paragraph{Naturalness.} In its audit, GPT-5.5 rated each CS conversation from 1 to 5. Table~\ref{tab:natural} restricts the verified subset further to conversations rated 4 or 5. The Dravidian parsing penalty (32.0\,pp) and the French, Spanish, and Russian one (9.1\,pp) are unchanged, so lower naturalness does not explain the pair effect.

\section{Automatic Audit}
\label{appendix:audit}

\begin{table*}[t]
\tablestyle{4pt}{1.1}
\begin{tabular}{@{}lx{52}x{30}x{30}x{82}x{30}x{30}@{}}
\toprule
 & Twins & \multicolumn{3}{c}{Parsing penalty (pp)} & \multicolumn{2}{c}{Drift share (\%)} \\
\cmidrule(lr){3-5}\cmidrule(l){6-7}
Conversations & Drav./Eur. & Drav. & Eur. & Difference & Drav. & Eur. \\
\midrule
All audited & 120 / 90 & 30.2 & 7.5 & 22.7 [18.0, 27.3] & 27 & 84 \\
Either judge & 83 / 87 & 29.7 & 7.5 & 22.2 [16.8, 27.3] & 27 & 84 \\
Both judges & 46 / 74 & 29.5 & 7.6 & 21.9 [15.1, 28.2] & 29 & 84 \\
\bottomrule
\end{tabular}
\caption{\textbf{The pair effect holds on twins that LLM judges call equivalent.} Audited conversations of the four Dravidian pairs (Drav.) and of French, Spanish, and Russian (Eur.), kept if GPT-4.1 or GPT-5.5 (either), or both, call the twins equivalent. Penalties average over the 13 models; intervals are 95\% bootstrap intervals over conversations.}
\label{tab:equiv}
\end{table*}

\begin{figure*}[t]
\centering
\begin{minipage}[t]{0.445\textwidth}
\vspace{0pt}\centering
\tablestyle{2pt}{1.1}
\begin{tabular}{@{}lx{31}x{31}x{31}x{38}@{}}
\toprule
& & & & \\
\cmidrule[0pt](l){2-5}
Pair & \makecell{Natural.\\(1--5)} & \makecell{$\geq$4\\(\%)} & \makecell{Equiv.\\(\%)} & \makecell{Lang.\\agree (\%)} \\
\midrule
\grouprow{5}{South Asian (romanized)}
\quad Hindi & 4.8 & 98 & 90 & 98 (1/0) \\
\quad Tamil & 4.2 & 83 & 50 & 98 (0/1) \\
\quad Telugu & 3.9 & 75 & 37 & 87 (5/0) \\
\quad Malayalam & 3.7 & 60 & 27 & 83 (7/1) \\
\quad Kannada & 3.8 & 73 & 40 & 80 (9/1) \\
\grouprow{5}{East Asian}
\quad Korean & 4.4 & 88 & 73 & 98 (0/1) \\
\quad Chinese & 4.3 & 95 & 63 & 100 (0/0) \\
\grouprow{5}{European}
\quad French & 4.4 & 97 & 93 & 98 (1/0) \\
\quad Spanish & 4.5 & 98 & 87 & 100 (0/0) \\
\quad Russian & 4.3 & 88 & 67 & 96 (0/2) \\
\bottomrule
\end{tabular}
\captionof{table}{Automatic audit per language pair with two LLM judges (GPT-5.5, GPT-4.1). Naturalness is the mean 1--5 rating over 30 CS prompts and both judges; $\geq$4 is the share of ratings of 4 or 5; Equiv.\ is the share of prompts that both judges call equivalent to the English twin. Lang.\ agree is the agreement of the rule-based output-language check with the judges on replies where the judges agree; in parentheses, replies the rule counts as English but the judges do not, and the reverse.}
\label{tab:audit}
\end{minipage}\hfill
\begin{minipage}[t]{0.53\textwidth}
\vspace{0pt}\centering
\tablestyle{4pt}{1.1}
\begin{tabular}{@{}lx{32}x{32}x{26}x{28}@{}}
\toprule
& \multicolumn{2}{c}{Naturalness (1 to 5)} & \multicolumn{2}{c}{Majority yes (\%)} \\
\cmidrule(lr){2-3}\cmidrule(l){4-5}
Pair & \makecell{Strict\\raters} & \makecell{Lenient\\rater} & Same & Stated \\
\midrule
\grouprow{5}{South Asian (romanized)}
\quad Hindi & 3.8 & 4.2 & 100 & 94 \\
\quad Tamil & 3.4 & 4.3 & 77 & 88 \\
\quad Telugu & 2.9 & 3.9 & 77 & 83 \\
\quad Malayalam & 2.8 & 4.5 & 50 & 59 \\
\quad Kannada & 3.0 & 4.1 & 77 & 80 \\
\grouprow{5}{East Asian}
\quad Korean & 3.4 & 4.3 & 90 & 80 \\
\quad Chinese & 3.5 & 4.4 & 83 & 69 \\
\grouprow{5}{European}
\quad French & 3.5 & 4.5 & 93 & 87 \\
\quad Spanish & 3.7 & 4.1 & 97 & 77 \\
\quad Russian & 3.3 & 4.0 & 90 & 77 \\
\midrule
\hlrow Dravidian & \textbf{3.0} & 4.2 & \textbf{70} & 78 \\
\hlrow Fr, Es, Ru & \textbf{3.5} & 4.2 & \textbf{93} & 80 \\
\bottomrule
\end{tabular}
\captionof{table}{\textbf{Native speakers find the Dravidian prompts less natural and their twins less often equivalent, but their constraints as well stated.} Three raters rate the 30 audit conversations of each pair. Strict raters: mean of the two raters with the lowest average naturalness score in that pair; lenient rater: the third. Same: the majority says the CS request asks for the same thing as its English twin; Stated: the majority finds a checked constraint in the CS text. The last two rows average the Dravidian pairs (Ta, Te, Ml, Kn) and French, Spanish, and Russian.}
\label{tab:panel}
\end{minipage}
\end{figure*}

In addition to the fidelity check above, we audit a stratified sample with two LLM judges, GPT-5.5 and GPT-4.1 (o3-mini was planned but was retired from the API during the audit). Neither generated the data (GPT-4o did), and both are used only to check the benchmark, never to score models. These ratings are automatic; native speakers rated the same 300 conversations (Appendix~\ref{appendix:native}).

\paragraph{Prompt naturalness and equivalence.}
For each language pair we sample ten CS conversations per turn depth (300 in total, fixed seed). Each judge sees the CS user turns and the English twin and returns (i) a naturalness rating from 1 (implausible) to 5 (fully natural) for a fluent bilingual typing to a chatbot in an informal professional setting, and (ii) whether the two versions ask for the same task with exactly the same constraints. The mean rating is 4.2 (86\% of ratings are 4 or 5 and 2\% are 1 or 2), and the two judges' ratings correlate with Spearman $\rho=0.44$. Both judges call the CS prompt equivalent to its twin in 63\% of cases, and at least one judge does in 84\%. By construction the twins share the same constraint objects (we verified this for all 6,000 pairs), so a ``not equivalent'' verdict concerns how the constraint is worded, not the verifier.

\paragraph{Equivalent twins only.} If a CS prompt and its twin ask for different things, a model that reads the CS prompt correctly can be scored as failing. We therefore recompute the penalties on the conversations the LLM judges call equivalent (Table~\ref{tab:equiv}). These judgments are automatic, not human. The Dravidian parsing penalty stays near 30\,pp, about 22\,pp above that of French, Spanish, and Russian, even when both judges must agree.

\paragraph{Output-language check.}
We sample 60 replies to CS prompts per pair, pooled over the 13 models (we keep the replies whose example has an output-language requirement), and ask each judge whether the reply is primarily in English. The judges agree with each other on 96\% of replies. On the 466 replies where they agree, the rule-based check (Appendix~\ref{appendix:verifiers}) matches their label in 94\% of cases. Table~\ref{tab:audit} gives per-pair results, including how often the rule counts a reply as English when the judges do not (missed drift), which would move penalty from drift to parsing. For romanized Telugu, Kannada, and Malayalam, where the rule relies on \texttt{langdetect}, the rule misses 21 of 134 judged replies, or 20 to 27\% of the replies it labels English. To bound the effect, we scale the CS full pass rate of each model on these pairs by one minus the measured miss rate; their mean drift share rises from 22--27\% to 31--35\%, against 76 to 82\% for French, Spanish, and Russian.

\section{Native-Speaker Study}
\label{appendix:native}

This study asks whether native speakers read the CS prompts as natural and as equivalent to their English twins. Raters judged only the data; no model output was shown, and no reported score depends on a rating.

\paragraph{Raters.} Each of the ten pairs has three raters. Twelve raters were personal contacts of the authors, and the others were recruited online. All were unpaid adult volunteers with self-reported native or fluent command of the language and of English. None had taken part in creating the data or had seen it, or the LLM labels, before. We recorded no information about raters beyond self-reported fluency.

\paragraph{Protocol.} The protocol was fixed before any ratings were collected. For each pair, raters saw the same 30 conversations as the two LLM judges of Appendix~\ref{appendix:audit} and worked alone. They first rated the CS request by itself for naturalness (1 to 5). They then saw its English twin and answered whether the two ask for the same thing and, for each constraint the verifier checks, whether the CS text asks for it. Two attention checks per set paired a request with the English twin of a different item, and raters who failed one were excluded from that set. The kept ratings cover 300 conversations with three raters each, 900 in total.

\paragraph{Equivalence and constraints.} By majority vote, the English twin asks for the same thing in 83\% of items, and the CS text states the checked constraints in 79\% of cases (Table~\ref{tab:panel}). The Dravidian pairs trail French, Spanish, and Russian clearly on matching twins (70 against 93\%) but not on stated constraints (78 against 80\%). Malayalam is the weakest pair on both questions (50 and 59\%); the other three Dravidian pairs average 77 and 84\%. Pairwise raw agreement is 91\% on constraints and 79\% on whether the twins match, with Gwet's AC1~\citep{gwet2008computing} of 0.86 and 0.67.

\paragraph{Naturalness.} Raters give the Dravidian prompts 3.4 of 5 on average, against 3.7 for French, Spanish, and Russian. They use the scale differently: the two stricter raters of each pair average 3.0 (``understandable but stilted'') on the Dravidian pairs and 3.5 on French, Spanish, and Russian, while the most lenient rater averages 4.2 on both. Agreement on naturalness is therefore lower (mean rank correlation 0.32). Romanized Indian-language CS has no standard spelling and varies by region and register, so part of this disagreement may be real variation between speakers.

\paragraph{Comparison with the LLM judges.} On the same conversations the LLM judges are more lenient (mean naturalness 4.2 against 3.6), but they order the ten pairs much as the native speakers do ($r{=}0.90$ on naturalness and $r{=}0.90$ on twin equivalence, over the pair means of Tables~\ref{tab:audit} and~\ref{tab:panel}). We therefore use LLM ratings to compare pairs or to select subsets (Table~\ref{tab:natural}), not as absolute measures of quality.

\section{SSR: Soft Satisfaction Rate}
\label{appendix:ssr}

\begin{table*}[t]
\tablestyle{3pt}{1.1}
  \begin{tabular}{lx{32}x{32}x{32}x{32}x{32}x{32}x{32}x{32}x{32}x{32}}
    \toprule
    & \multicolumn{5}{c}{(a) South Asian language pairs} & \multicolumn{5}{c}{(b) Other language pairs} \\
    \cmidrule(lr){2-6} \cmidrule(lr){7-11}
    Model & Hindi & Tamil & Telugu & Malay. & \makebox[0pt]{Kannada} & Korean & Chinese & French & Spanish & Russian \\
    \midrule
\sectionrow{11}{(i) SSR English baseline (\%)}
\grouprow{11}{Frontier closed API}
    \quad GPT-5.5 & 91.5 & 92.4 & 91.9 & 91.3 & 90.7 & 91.2 & 91.0 & 91.8 & 92.0 & 93.4 \\
    \quad GPT-4o & 87.3 & 86.5 & 86.1 & 85.0 & 85.8 & 86.5 & 85.6 & 86.4 & 87.9 & 88.4 \\
    \quad GPT-4o-Mini & 88.2 & 88.0 & 87.1 & 85.4 & 86.6 & 87.4 & 86.0 & 86.5 & 87.7 & 88.2 \\
\grouprow{11}{Reasoning models}
    \quad o1 & 90.9 & 91.7 & 91.2 & 90.1 & 90.0 & 91.2 & 90.6 & 91.7 & 92.5 & 93.8 \\
    \quad o3-mini & 91.9 & 92.0 & 92.3 & 89.6 & 90.5 & 91.8 & 91.0 & 92.1 & 92.5 & 94.2 \\
\grouprow{11}{Qwen3 scale ablation}
    \quad Qwen3-4B & 88.0 & 88.6 & 85.9 & 84.5 & 85.7 & 87.0 & 84.4 & 86.7 & 87.7 & 87.8 \\
    \quad Qwen3-8B & 88.3 & 88.1 & 85.8 & 84.0 & 84.9 & 87.1 & 83.2 & 86.2 & 87.8 & 87.4 \\
    \quad Qwen3-14B & 85.6 & 87.5 & 86.6 & 85.1 & 84.8 & 87.1 & 83.8 & 86.8 & 87.8 & 88.7 \\
\grouprow{11}{Other open-weight}
    \quad Llama-3.1-8B & 81.7 & 81.7 & 78.9 & 78.7 & 79.5 & 80.1 & 77.6 & 80.6 & 81.8 & 80.2 \\
    \quad Llama-3.2-3B & 80.6 & 79.2 & 78.6 & 77.0 & 78.2 & 79.7 & 80.4 & 80.9 & 81.9 & 82.3 \\
    \quad Phi-4 (14B) & 78.4 & 77.6 & 76.4 & 74.6 & 75.6 & 77.4 & 76.2 & 77.7 & 78.3 & 79.0 \\
    \quad Phi-4-Mini & 84.0 & 82.9 & 83.3 & 82.0 & 80.8 & 84.0 & 81.5 & 83.6 & 85.2 & 85.0 \\
    \quad Mistral-7B & 68.2 & 70.4 & 69.2 & 67.8 & 66.5 & 67.7 & 68.3 & 67.5 & 68.1 & 67.7 \\
    \midrule
\sectionrow{11}{(ii) $\Delta$SSR = SSR(EN) $-$ SSR(CS) (pp)}
\grouprow{11}{Frontier closed API}
    \quad GPT-5.5 & 11.4 & 9.9 & 5.2 & 11.2 & 11.3 & 23.5 & 28.0 & 25.6 & 23.1 & 23.0 \\
    \quad GPT-4o & 21.0 & 17.9 & 15.4 & 15.7 & 21.2 & 32.7 & 37.4 & 31.9 & 29.9 & 28.8 \\
    \quad GPT-4o-Mini & 15.9 & 15.0 & 11.9 & 17.9 & 20.4 & 33.1 & 40.6 & 32.2 & 29.0 & 30.8 \\
\grouprow{11}{Reasoning models}
    \quad o1 & 21.5 & 26.5 & 24.7 & 31.7 & 26.0 & 26.8 & 32.2 & 28.3 & 27.9 & 25.2 \\
    \quad o3-mini & 18.7 & 19.8 & 17.1 & 22.3 & 22.2 & 26.4 & 31.1 & 28.4 & 27.2 & 24.9 \\
\grouprow{11}{Qwen3 scale ablation}
    \quad Qwen3-4B & 30.2 & 51.0 & 43.1 & 46.7 & 43.3 & 29.9 & 42.2 & 32.0 & 28.3 & 26.7 \\
    \quad Qwen3-8B & 27.3 & 54.4 & 46.1 & 50.2 & 46.8 & 34.4 & 44.8 & 30.9 & 28.2 & 27.1 \\
    \quad Qwen3-14B & 20.1 & 47.6 & 45.6 & 46.1 & 41.8 & 34.1 & 41.1 & 29.8 & 24.9 & 26.1 \\
\grouprow{11}{Other open-weight}
    \quad Llama-3.1-8B & 31.5 & 41.0 & 33.8 & 34.8 & 36.0 & 33.6 & 32.3 & 33.6 & 31.5 & 33.8 \\
    \quad Llama-3.2-3B & 35.8 & 37.6 & 32.1 & 34.0 & 30.0 & 33.7 & 33.5 & 36.8 & 36.7 & 34.4 \\
    \quad Phi-4 (14B) & 9.5 & 24.7 & 23.0 & 24.9 & 21.6 & 27.1 & 33.6 & 30.9 & 23.5 & 29.3 \\
    \quad Phi-4-Mini & 32.0 & 36.4 & 35.0 & 36.9 & 32.3 & 33.4 & 36.8 & 32.2 & 30.5 & 33.6 \\
    \quad Mistral-7B & 10.6 & 30.8 & 24.6 & 28.2 & 23.9 & 24.3 & 27.6 & 27.4 & 22.5 & 21.3 \\
    \bottomrule
  \end{tabular}
  \caption{Soft Satisfaction Rate (SSR), the mean fraction of constraints satisfied per reply (including the implicit language check). (i) English baseline SSR. (ii) $\Delta$SSR; all entries are positive (smallest 5.2\,pp) and significant ($q{<}0.001$, paired Wilcoxon with Benjamini-Hochberg correction). $\Delta$SSR is smaller than $\Delta$CSR because SSR gives partial credit.}
  \label{tab:ssr_full}
\end{table*}

The Soft Satisfaction Rate (SSR) measures the mean fraction of individual sub-constraints satisfied per response, giving partial credit when a model satisfies some but not all constraints in a multi-constraint example. SSR provides a finer-grained signal than CSR, which requires all constraints to be simultaneously satisfied for a pass. The gap between $\Delta$CSR and $\Delta$SSR is informative: a small gap indicates all-or-nothing failures (the model either passes completely or fails all constraints), while a large gap indicates partial compliance. All $\Delta$SSR entries in Table~\ref{tab:ssr_full} are positive and significant ($q{<}0.001$), so every model degrades under CS even with partial credit (Section~\ref{sec:q1}).

Qwen3 shows the largest $\Delta$SSR on Dravidian pairs (Qwen3-8B Tamil: $54.4$\,pp; Malayalam: $50.2$\,pp) compared to Hindi ($27.3$\,pp), consistent with its parsing-dominated failure profile (Section~\ref{sec:q2}). GPT-5.5 shows the smallest $\Delta$SSR overall (17.2\,pp on average), particularly on South Asian pairs (Telugu: $5.2$\,pp), so it often satisfies most constraints of a conversation even when it misses one. Averaged over models, $\Delta$SSR is smallest for Hindi (22.0\,pp) and largest for Chinese (35.5\,pp).

\section{CCSR: Consistent Continuity Satisfaction Rate}
\label{appendix:ccsr}

\begin{table*}[t]
\tablestyle{3pt}{1.1}
  \begin{tabular}{lx{32}x{32}x{32}x{32}x{32}x{32}x{32}x{32}x{32}x{32}}
    \toprule
    & \multicolumn{5}{c}{(a) South Asian language pairs} & \multicolumn{5}{c}{(b) Other language pairs} \\
    \cmidrule(lr){2-6} \cmidrule(lr){7-11}
    Model & Hindi & Tamil & Telugu & Malay. & \makebox[0pt]{Kannada} & Korean & Chinese & French & Spanish & Russian \\
    \midrule
\sectionrow{11}{(i) CCSR English baseline (\%)}
\grouprow{11}{Frontier closed API}
    \quad GPT-5.5 & 73.4 & 73.6 & 75.3 & 73.6 & 71.3 & 71.0 & 76.0 & 71.6 & 68.7 & 75.9 \\
    \quad GPT-4o & 60.3 & 56.1 & 60.5 & 57.2 & 57.0 & 58.3 & 59.4 & 57.9 & 59.8 & 61.2 \\
    \quad GPT-4o-Mini & 64.5 & 61.4 & 64.5 & 60.1 & 59.8 & 60.8 & 61.5 & 60.1 & 60.6 & 63.8 \\
\grouprow{11}{Reasoning models}
    \quad o1 & 73.8 & 73.3 & 75.0 & 73.3 & 70.0 & 70.9 & 74.5 & 73.8 & 73.2 & 77.9 \\
    \quad o3-mini & 75.3 & 74.9 & 77.5 & 71.5 & 70.0 & 72.2 & 75.5 & 76.1 & 71.9 & 78.7 \\
\grouprow{11}{Qwen3 scale ablation}
    \quad Qwen3-4B & 65.3 & 64.4 & 61.8 & 59.4 & 59.2 & 60.8 & 58.5 & 63.2 & 60.0 & 63.4 \\
    \quad Qwen3-8B & 66.3 & 64.0 & 60.6 & 59.0 & 59.0 & 63.2 & 57.0 & 63.1 & 61.1 & 64.8 \\
    \quad Qwen3-14B & 59.2 & 63.3 & 63.5 & 61.3 & 59.2 & 61.7 & 58.4 & 64.8 & 61.2 & 66.3 \\
\grouprow{11}{Other open-weight}
    \quad Llama-3.1-8B & 51.3 & 49.7 & 45.5 & 47.5 & 47.3 & 48.3 & 47.2 & 46.9 & 47.1 & 47.0 \\
    \quad Llama-3.2-3B & 47.9 & 44.1 & 42.2 & 43.5 & 42.2 & 46.9 & 48.0 & 48.8 & 47.8 & 50.1 \\
    \quad Phi-4 (14B) & 39.5 & 36.3 & 36.0 & 35.8 & 35.8 & 38.4 & 40.4 & 38.9 & 38.7 & 40.8 \\
    \quad Phi-4-Mini & 53.7 & 49.6 & 51.6 & 51.2 & 49.9 & 54.5 & 51.0 & 53.9 & 53.8 & 55.4 \\
    \quad Mistral-7B & 30.0 & 28.3 & 26.7 & 28.6 & 26.5 & 28.9 & 30.8 & 28.9 & 29.3 & 29.0 \\
    \midrule
\sectionrow{11}{(ii) $\Delta$CCSR = CCSR(EN) $-$ CCSR(CS) (pp)}
\grouprow{11}{Frontier closed API}
    \quad GPT-5.5 & 15.2 & 15.3 & 12.2 & 19.3 & 18.0 & 31.6 & 42.7 & 34.4 & 31.9 & 33.1 \\
    \quad GPT-4o & 25.0 & 19.6 & 21.2 & 17.6 & 23.0 & 31.0 & 39.9 & 33.4 & 31.4 & 32.7 \\
    \quad GPT-4o-Mini & 21.8 & 22.0 & 23.3 & 22.1 & 24.3 & 33.1 & 42.3 & 33.3 & 31.3 & 38.0 \\
\grouprow{11}{Reasoning models}
    \quad o1 & 31.7 & 34.7 & 33.8 & 38.1 & 30.4 & 35.1 & 44.0 & 37.3 & 38.0 & 36.7 \\
    \quad o3-mini & 27.4 & 28.8 & 28.4 & 28.3 & 24.6 & 33.2 & 43.7 & 38.4 & 36.9 & 37.1 \\
\grouprow{11}{Qwen3 scale ablation}
    \quad Qwen3-4B & 33.3 & 57.4 & 53.4 & 51.7 & 47.7 & 29.7 & 37.4 & 31.7 & 28.2 & 28.1 \\
    \quad Qwen3-8B & 32.3 & 56.8 & 50.9 & 51.7 & 47.3 & 34.1 & 36.9 & 31.8 & 31.3 & 32.2 \\
    \quad Qwen3-14B & 24.3 & 50.9 & 52.6 & 49.1 & 44.9 & 32.2 & 37.5 & 31.1 & 27.4 & 31.6 \\
\grouprow{11}{Other open-weight}
    \quad Llama-3.1-8B & 29.0 & 38.1 & 35.1 & 36.0 & 33.6 & 30.3 & 29.1 & 28.1 & 25.2 & 27.6 \\
    \quad Llama-3.2-3B & 33.1 & 36.3 & 33.0 & 33.6 & 28.8 & 28.4 & 28.2 & 30.3 & 30.1 & 29.8 \\
    \quad Phi-4 (14B) & 11.8 & 27.2 & 25.6 & 25.1 & 21.8 & 19.6 & 26.4 & 19.9 & 16.5 & 22.3 \\
    \quad Phi-4-Mini & 38.8 & 42.6 & 41.0 & 41.4 & 38.0 & 32.3 & 32.1 & 28.9 & 28.9 & 33.3 \\
    \quad Mistral-7B & 10.4 & 23.6 & 19.8 & 21.8 & 17.1 & 13.9 & 16.5 & 13.1 & 11.6 & 11.5 \\
    \bottomrule
  \end{tabular}
  \caption{Consistent Continuity Satisfaction Rate (CCSR) on multi-turn conversations. (i) English baseline, from 26.5\% (Mistral-7B on Kannada) to 78.7\% (o3-mini on Russian). (ii) $\Delta$CCSR.}
  \label{tab:ccsr_full}
\end{table*}

The Consistent Continuity Satisfaction Rate (CCSR) measures multi-turn constraint persistence: for each intermediate turn $t \geq 2$, it computes the fraction of (example, turn) pairs where all constraints introduced through turn $t$ are simultaneously satisfied in the turn-$t$ response. CCSR is strictly harder than single-turn CSR because it requires the model to maintain every previously introduced constraint as new ones accumulate, analogous to the constraint-chaining difficulty studied in monolingual multi-turn benchmarks~\citep{chen2024multiif}. It complements the robustness analysis in Appendix~\ref{appendix:robustness}.

English baseline CCSR is lower than CSR for every model (by 6 to 8\,pp on average), because every intermediate turn must satisfy the constraints in force. Under CS (Table~\ref{tab:ccsr_full}), $\Delta$CCSR follows $\dcsr$: most open-weight models lose most on the Dravidian pairs, and Phi-4-Mini loses 38 to 43\,pp on Hindi and the Dravidian pairs against 29 to 33\,pp on the other five.

\section{Robustness and Breakdowns}
\label{appendix:robustness}

\begin{table*}[t]
\tablestyle{1.5pt}{1.1}
\begin{tabular}{l@{\hspace{6pt}}lx{32}x{32}x{32}x{32}x{32}x{32}x{32}x{32}x{32}x{32}x{32}}
\toprule
 & & Hindi & Tamil & Telugu & Malay. & \makebox[0pt]{Kannada} & Korean & Chinese & French & Spanish & Russian & Mean \\
\midrule
\multirow{2}{*}{Turn 1} & full & 41.6 & 51.9 & 46.5 & 48.5 & 50.4 & 54.7 & 56.1 & 62.3 & 60.0 & 58.9 & 53.1 \\
 & pure & 15.0 & 37.3 & 35.7 & 37.7 & 36.3 & 14.9 & 21.8 & 11.6 & 9.5 & 7.3 & 22.7 \\
\midrule
\multirow{2}{*}{Turn 2} & full & 29.6 & 39.0 & 34.4 & 38.2 & 34.1 & 36.1 & 38.3 & 43.0 & 43.3 & 43.1 & 37.9 \\
 & pure & 14.6 & 30.0 & 26.8 & 31.4 & 26.7 & 14.4 & 21.6 & 9.9 & 7.7 & 8.4 & 19.1 \\
\midrule
\multirow{2}{*}{Turn 3} & full & 31.9 & 38.1 & 35.7 & 35.9 & 36.4 & 38.7 & 40.0 & 38.9 & 37.7 & 40.0 & 37.3 \\
 & pure & 13.7 & 26.9 & 27.9 & 27.8 & 27.1 & 15.6 & 25.1 & 11.5 & 9.3 & 10.3 & 19.5 \\
\bottomrule
\end{tabular}
\caption{Penalty by turn depth (pp), averaged over the 13 models, under the full and pure conditions. The last column averages over pairs. Both components are largest at turn 1, and the Dravidian pairs keep the largest pure penalty at every depth.}
\label{tab:depth_main}
\end{table*}

\begin{table*}[t]
\tablestyle{2.5pt}{1.1}
\begin{tabular}{l@{\hspace{6pt}}lx{32}x{32}x{32}x{32}x{32}x{32}x{32}x{32}x{32}x{32}}
\toprule
 & & Hindi & Tamil & Telugu & Malay. & \makebox[0pt]{Kannada} & Korean & Chinese & French & Spanish & Russian \\
\midrule
\multirow{2}{*}{None} & full & 31.6 & 40.2 & 36.9 & 34.6 & 39.0 & 42.1 & 37.4 & 47.4 & 46.1 & 44.1 \\
 & pure & 11.1 & 29.0 & 28.9 & 25.9 & 29.7 & 9.7 & 15.0 & 9.4 & 9.5 & 6.6 \\
\midrule
\multirow{2}{*}{Semantic} & full & 38.0 & 48.7 & 41.9 & 46.8 & 43.6 & 47.5 & 48.7 & 52.6 & 51.5 & 50.4 \\
 & pure & 16.4 & 35.8 & 32.4 & 38.0 & 32.3 & 18.1 & 25.5 & 12.5 & 8.8 & 8.5 \\
\midrule
\multirow{2}{*}{Compound} & full & 31.6 & 39.7 & 37.4 & 36.9 & 37.1 & 38.5 & 45.3 & 42.9 & 43.6 & 46.4 \\
 & pure & 14.8 & 28.8 & 29.1 & 28.6 & 27.3 & 14.4 & 25.5 & 10.3 & 8.5 & 10.4 \\
\bottomrule
\end{tabular}
\caption{Penalty (pp) by semantic tension between the task topic and a banned word, averaged over the 13 models. Semantic tension changes the pure penalty by +5.3\,pp on average (22.8 against 17.5\,pp without tension) and keeps the ordering of the pairs.}
\label{tab:tension}
\end{table*}

\begin{figure*}[t]
\centering
\includegraphics[width=0.9\textwidth]{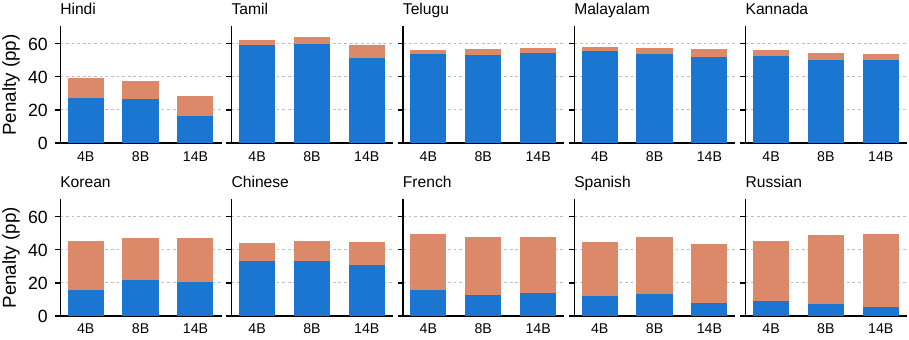}
\caption{\textbf{Scale changes the penalty little.} Parsing failure (blue) and drift (orange) at 4B, 8B, and 14B for each language pair. Both components change by a few points in most pairs; the largest change is the drop in parsing failure on Hindi.}
\label{fig:qwen3_scale}
\end{figure*}

\begin{table}[t]
\tablestyle{3pt}{1.1}
\begin{tabular}{@{}lx{26}x{42}x{42}@{}}
\toprule
 & & \multicolumn{2}{c}{$\dcsrpure$} \\
\cmidrule(l){3-4}
Mechanism & $\dcsrfull$ & Dravidian & Fr/Es/Ru \\
\midrule
Negation marker & 57.0 & 41.3 & 9.5 \\
Numeral word & 52.9 & 35.9 & 9.3 \\
Retroactive constraint & 46.5 & 32.4 & 10.5 \\
Compound delivery & 44.4 & 32.3 & 18.7 \\
Negation scope & 40.4 & 27.5 & $-$0.3 \\
Spatial deixis & 34.9 & 19.6 & 9.8 \\
Cold CS injection & 27.9 & 26.2 & 7.3 \\
Placement anchor & 22.9 & 19.4 & 9.1 \\
\bottomrule
\end{tabular}
\caption{\textbf{Native negation markers and numeral words cost the most, and every mechanism hurts the Dravidian pairs more.} Penalty by CS delivery mechanism (pp, mean over 13 models); $\dcsrpure$ is shown for the Dravidian pairs and for French, Spanish, and Russian. Per-pair values are in Table~\ref{tab:mechanisms_results}.}
\label{tab:mech}
\end{table}

\begin{table*}[t]
\tablestyle{1pt}{1.1}
\begin{tabular}{l@{\hspace{6pt}}lx{32}x{32}x{32}x{32}x{32}x{32}x{32}x{32}x{32}x{32}}
\toprule
 & & Hindi & Tamil & Telugu & Malay. & \makebox[0pt]{Kannada} & Korean & Chinese & French & Spanish & Russian \\
\midrule
\multirow{2}{*}{Negation marker} & full & 47.8 & 55.7 & 51.6 & 55.9 & 55.8 & 57.9 & 62.6 & 61.5 & 63.2 & 61.7 \\
 & pure & 19.9 & 41.0 & 39.4 & 44.6 & 40.2 & 20.6 & 25.6 & 11.6 & 8.9 & 8.0 \\
\midrule
\multirow{2}{*}{Numeral word} & full & 40.1 & 55.7 & 46.0 & 43.3 & 49.4 & 59.0 & 49.1 & 69.2 & 59.6 & 61.5 \\
 & pure & 11.1 & 40.1 & 36.6 & 31.3 & 35.5 & 10.2 & 19.9 & 11.8 & 8.7 & 7.5 \\
\midrule
\multirow{2}{*}{Spatial deixis} & full & 19.2 & 29.3 & 25.7 & 27.5 & 29.9 & 32.8 & 41.6 & 53.1 & 47.7 & 43.1 \\
 & pure & 2.6 & 17.4 & 18.4 & 21.4 & 21.2 & 0.7 & 9.5 & 11.5 & 13.4 & 4.4 \\
\midrule
\multirow{2}{*}{Negation scope} & full & 35.6 & 37.9 & 36.9 & 54.5 & 8.5 & 34.6 & 50.0 & 48.7 & 25.6 & 74.4 \\
 & pure & 20.8 & 25.4 & 28.8 & 52.6 & 3.4 & 23.1 & 41.0 & 9.4 & $-$2.6 & $-$7.7 \\
\midrule
\multirow{2}{*}{Compound delivery} & full & 37.2 & 46.9 & 36.9 & 34.8 & 69.2 & 10.3 & 53.1 & 51.3 & 44.2 & 62.8 \\
 & pure & 12.8 & 36.3 & 23.1 & 27.6 & 42.3 & 5.1 & 12.5 & 8.5 & 25.6 & 21.8 \\
\midrule
\multirow{2}{*}{Retroactive constr.} & full & 40.2 & 47.9 & 43.0 & 43.6 & 41.8 & 49.6 & 49.6 & 49.5 & 50.8 & 51.8 \\
 & pure & 17.7 & 34.2 & 32.3 & 33.2 & 29.6 & 20.7 & 30.2 & 11.9 & 9.3 & 10.4 \\
\midrule
\multirow{2}{*}{Cold CS injection} & full & 22.6 & 31.9 & 27.0 & 36.1 & 26.5 & 19.3 & 22.7 & 33.9 & 29.8 & 32.0 \\
 & pure & 12.1 & 25.9 & 23.9 & 31.6 & 23.2 & 7.0 & 12.2 & 9.1 & 5.8 & 7.0 \\
\midrule
\multirow{2}{*}{Placement anchor} & full & 18.5 & 25.0 & 19.5 & 22.6 & 28.8 & 20.8 & 24.9 & 23.5 & 22.0 & 24.4 \\
 & pure & 8.3 & 18.2 & 15.9 & 18.5 & 24.9 & 6.3 & 15.2 & 9.0 & 9.0 & 9.2 \\
\bottomrule
\end{tabular}
\caption{Penalty (pp) by delivery mechanism under the full and pure conditions, averaged over the 13 models. Negation markers cost 48 to 63\,pp under the full condition. Cells for compound delivery and negation scope contain few examples and are noisy.}
\label{tab:mechanisms_results}
\end{table*}

\begin{table*}[t]
\tablestyle{2pt}{1.1}
\begin{tabular}{l@{\hspace{6pt}}lx{32}x{32}x{32}x{32}x{32}x{32}x{32}x{32}x{32}x{32}}
\toprule
 & & Hindi & Tamil & Telugu & Malay. & \makebox[0pt]{Kannada} & Korean & Chinese & French & Spanish & Russian \\
\midrule
\multirow{2}{*}{Lexical ban} & full & 44.4 & 34.4 & 33.5 & 30.1 & 41.4 & 54.1 & 59.7 & 56.3 & 60.4 & 61.8 \\
 & pure & 9.4 & 11.5 & 16.3 & 15.4 & 16.5 & 21.0 & 30.0 & 9.4 & 10.5 & 9.6 \\
\midrule
\multirow{2}{*}{Count} & full & 21.5 & 20.4 & 13.8 & 13.8 & 21.9 & 28.8 & 31.1 & 43.1 & 34.9 & 36.7 \\
 & pure & 6.5 & 10.5 & 6.9 & 7.8 & 11.0 & 4.1 & 13.3 & 7.5 & 7.3 & 5.5 \\
\midrule
\multirow{2}{*}{Placement} & full & 18.3 & 19.8 & 9.5 & 25.4 & 24.4 & 23.6 & 37.4 & 44.4 & 31.9 & 35.6 \\
 & pure & 2.5 & 11.1 & 5.6 & 20.6 & 11.9 & 4.1 & 10.6 & 11.9 & 11.9 & $-$3.0 \\
\bottomrule
\end{tabular}
\caption{Penalty by constraint class (pp) for GPT-4o alone, under the full and pure conditions. Pooled results over 13 models are in Table~\ref{tab:class}.}
\label{tab:class_gpt4o}
\end{table*}

This section checks that the drift and parsing split does not depend on turn depth, semantic tension, constraint class, or delivery mechanism. Unless noted, tables average over the 13 models. Table~\ref{tab:depth_main} shows that both penalty components are largest at turn 1, which is consistent with a single CS prompt giving the model no earlier context from which to infer the output language. The Dravidian pairs keep a parsing penalty of 27 to 38\,pp at every depth, while French, Spanish, and Russian stay between 7 and 12\,pp. Table~\ref{tab:tension} shows that semantic tension adds a few points to both components without changing the ordering of the pairs. Tables~\ref{tab:mech} and~\ref{tab:mechanisms_results} break the penalty down by delivery mechanism, and Table~\ref{tab:class_gpt4o} repeats the class breakdown for GPT-4o alone; the pattern of Table~\ref{tab:class} holds for the single model.

\section{Qwen3 Scale Ablation}
\label{appendix:scale}

This section gives the Qwen3 scale ablation behind Section~\ref{sec:q1}. On Hindi-English, parsing failure falls with scale ($26.9$, $26.3$, and $16.1$\,pp for 4B, 8B, and 14B), while the drift component stays between $11.1$ and $12.2$\,pp. On this pair, a larger model reads CS constraints better but chooses the output language no better. Figure~\ref{fig:qwen3_scale} extends this view across all ten language pairs.

\section{Negation-Swap Test}\label{appendix:negswap}

We test whether the native negation phrase itself drives the Dravidian parsing penalty. The test set is the 247 single-turn conversations of Tamil, Telugu, Malayalam, and Kannada whose delivery mechanism is a native negation marker and that still carry a lexical ban after the repair; we score only that ban. Each has three prompts that differ minimally: the released prompt, a prompt in which only the prohibition phrase is rewritten in plain English (``do not use the word \dots''), and a control in which an equal amount of other text (the opening request clause) is rewritten in English and the native negation phrase is left alone. GPT-4.1 produced the rewrites at temperature 0. A second GPT-4.1 pass checked that the native marker was gone and nothing else changed (and, for the control, that the native marker was intact); we kept the 278 of 429 candidate conversations that passed all checks and the code check that the banned word appears the same number of times. Of the 278 conversations, 247 keep a lexical ban in the repaired constraints (30 lose it and one was removed), and the test uses these 247. Models answer each prompt three times at temperature 0.7.

The negation rewrite raises the ban pass rate by 24.2 points for Qwen3-8B (95\% interval 18.6 to 29.7) and by 45.7 points for Llama-3.1-8B (41.4 to 50.2). The control raises it by 12.1 and 8.8 points, so more English alone explains part of the gain, and the negation phrase explains the rest (difference 12.0 points, 5.0 to 19.0, for Qwen3-8B; 37.0, 32.1 to 41.7, for Llama-3.1-8B).

\section{Remedy Details}
\label{appendix:remedy}

\begin{figure*}[t]
\centering
\begin{minipage}[t]{0.485\textwidth}
\vspace{0pt}\centering
\includegraphics[width=0.9\linewidth]{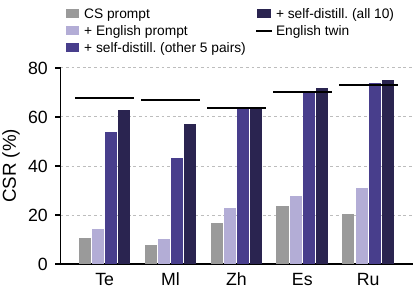}
\captionof{figure}{\textbf{Self-distillation transfers to unseen pairs.} CSR of Qwen3-8B on the five pairs the transfer model never saw. Black lines: base model on the English twins. Self-distillation reaches the English level on Chinese, Spanish, and Russian, but not on Telugu and Malayalam.}
\label{fig:remedy}
\end{minipage}\hfill
\begin{minipage}[t]{0.485\textwidth}
\vspace{0pt}\centering
\includegraphics[width=0.9\linewidth]{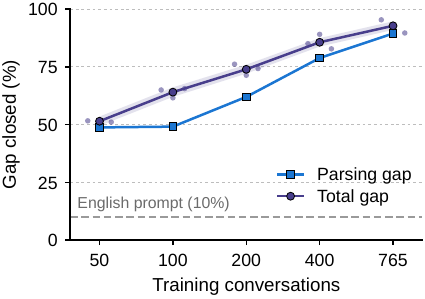}
\captionof{figure}{\textbf{Fifty self-generated conversations already close half of the gap.} Share of the EN-CS gap in CSR (purple; dots are seeds, band the 95\% interval of the seed mean) and of the parsing gap (blue) closed by self-distillation on Qwen3-8B. Dashed line: English prompt.}
\label{fig:scaling}
\end{minipage}
\end{figure*}

\begin{figure*}[t]
\centering
\begin{minipage}[t]{0.52\textwidth}
\vspace{0pt}\centering
\tablestyle{2pt}{1.05}
\begin{tabular}{@{}lx{20}x{22}x{34}x{32}x{32}@{}}
\toprule
\makecell[lt]{Training\\conversations} & Seeds & CSR & \makecell[t]{Gap\\closed} & \makecell[t]{Parsing\\closed} & \makecell[t]{English\\replies} \\
\midrule
0 (CS prompt) & -- & 17.3 & 0 & 0 & 45.6 \\
0 (+ EN prompt) & -- & 22.4 & 10 & 3 & 63.3 \\
50 & 3 & 43.5 & 51 & 49 & 88.1 \\
100 & 3 & 49.9 & 64 & 49 & 97.6 \\
200 & 3 & 55.0 & 74 & 62 & 98.9 \\
400 & 3 & 60.9 & 86 & 79 & 99.6 \\
\hlrow 765 (all) & 3 & 64.6 & 93 & 89 & 99.7 \\
English twin (ref.) & -- & 68.3 & 100 & 100 & -- \\
\bottomrule
\end{tabular}
\captionof{table}{Self-distillation with fewer training conversations (Qwen3-8B, 4,684 test conversations, three runs per seed; \%). CSR on CS prompts (last row: English twins). Gap closed: share of the EN-CS CSR gap recovered; parsing: same for pure CSR.}
\label{tab:scaling}
\end{minipage}\hfill
\begin{minipage}[t]{0.45\textwidth}
\vspace{0pt}\centering
\tablestyle{2pt}{1.05}
\begin{tabular}{@{}lx{19}x{19}x{19}x{19}x{19}x{19}@{}}
\toprule
& \multicolumn{2}{c}{IFEval} & \multicolumn{2}{c}{MMLU} & \multicolumn{2}{c}{GSM8K} \\
\cmidrule(lr){2-3}\cmidrule(lr){4-5}\cmidrule(l){6-7}
Model & Base & SD & Base & SD & Base & SD \\
\midrule
Qwen3-8B & 82.8 & 79.5 & 74.9 & 75.0 & 87.3 & 87.0 \\
Qwen3-4B & 78.6 & 77.8 & 70.1 & 69.8 & 85.2 & 85.5 \\
Phi-4-Mini & 71.2 & 66.0 & 68.6 & 68.5 & 82.0 & 81.3 \\
Llama-3.1-8B & 59.1 & 43.4 & 68.2 & 66.4 & 60.1 & 31.5 \\
\bottomrule
\end{tabular}
\captionof{table}{\textbf{Self-distillation keeps knowledge and math, except for Llama-3.1-8B, and costs some English IFEval.} Accuracy (\%) before (base) and after self-distillation (SD); IFEval prompt-level strict, MMLU and GSM8K 5-shot.}
\label{tab:general}
\end{minipage}
\end{figure*}

\paragraph{Split.} For each language pair and turn depth we shuffle example ids with a fixed seed and set aside the first 44, 43, and 43 (depths 1, 2, 3) as training candidates, 1,300 in total. Of the remaining 4,700 conversations, the 4,684 kept by the repair form the test set; candidates that were not used for training are excluded from testing, so the two never overlap.

\paragraph{Targets.} For each candidate, Qwen3-8B (non-thinking mode, temperature 0.7, same system prompt as the benchmark) answers the English twin eight times. The first rollout in which every reply passes every constraint as generated, including the English output language, becomes the target for the CS user turns of the same conversation. We keep at most 34, 33, and 33 conversations per pair and depth; 765 candidates had a passing rollout.

\paragraph{Training.} Every assistant turn is one training example, with the prompt rendered by the Qwen3 chat template exactly as at inference and the loss on reply tokens only. We train a LoRA adapter (rank 16, $\alpha=32$, dropout 0.05, on all attention and MLP projections) for two epochs with AdamW, learning rate $10^{-4}$, cosine schedule with 5\% warm-up, and an effective batch size of 8. We merge the adapter and evaluate with vLLM. Training takes under an hour on one NVIDIA L40S.

\paragraph{Evaluation.} Each condition runs three times per test conversation under the benchmark protocol. Prompting uses the sentence given in Section~\ref{sec:q3}. The base-model CS row reuses the main benchmark run of Qwen3-8B; a fresh run of the English twins with the remedy code reproduces it within 0.5\,pp overall (68.3 vs.\ 67.9\% CSR) and 2.7\,pp per pair.

\paragraph{Model licenses.} We use the public releases of the open-weight models under their own licenses: Apache 2.0 for Qwen3 and Mistral-7B, MIT for Phi-4 and Phi-4-Mini, and the Llama community licenses for Llama-3.1 and Llama-3.2. The closed models are accessed through the OpenAI API.

\vspace{\baselineskip}

\paragraph{General capabilities.} We evaluate base and self-distilled models (Qwen3-8B: seed 0) on IFEval~\citep{zhou2023instruction}, MMLU~\citep{hendrycks2021measuring}, and GSM8K~\citep{cobbe2021training} with the lm-evaluation-harness~\citep{biderman2024lessons} (Table~\ref{tab:general}). For Qwen3-8B, Qwen3-4B, and Phi-4-Mini, MMLU and GSM8K change by at most 0.7 points and English IFEval drops by 0.8 to 5.2 points, although the English twins of \csif improve. Llama-3.1-8B (gap closed: 63\%) loses more: IFEval falls from 59.1 to 43.4\% and GSM8K from 60.1 to 31.5\%.

\paragraph{Training-set size.} We train Qwen3-8B on nested random subsets of 50 to 400 of the 765 training conversations (three seeds; Figure~\ref{fig:scaling}, Table~\ref{tab:scaling}). The gap closed grows from 51\% (50) to 86\% (400) and 93\% (all). Drift disappears first (88\% English replies at 50, 98\% at 100), while only 49\% of the parsing gap closes at either size.

\end{document}